\pdfoutput=1
\documentclass[10pt,letterpaper]{article}
\usepackage{preprint}
\title{Learning While Preserving Old Predictions}
\hypersetup{pdftitle={Learning While Preserving Old Predictions},pdfauthor={Ning Shi, Zhanguang Xu, Langyue Gao, Hassan Khodaiemehr, Chen Feng}}
\begin{document}
\makepreprinttitle{%
Ning Shi\textsuperscript{1}\quad Zhanguang Xu\textsuperscript{1}\quad Langyue Gao\textsuperscript{2}\quad Hassan Khodaiemehr\textsuperscript{3}\quad Chen Feng\textsuperscript{3}}{%
\textsuperscript{1}Shanghai Bohan Shu Tech Com.\quad \textsuperscript{2}New York University\quad \textsuperscript{3}University of British Columbia}{%
\href{mailto:shining@newspiral.net}{shining@newspiral.net}\quad
\href{mailto:xuzhanguang@newspiral.net}{xuzhanguang@newspiral.net}\quad
\href{mailto:lg4344@nyu.edu}{lg4344@nyu.edu}\\
\href{mailto:hassan.khodaiemehr@ubc.ca}{hassan.khodaiemehr@ubc.ca}\quad
\href{mailto:chen.feng@ubc.ca}{chen.feng@ubc.ca}}
\begin{abstract}
Which weights should a model change while preserving its scores on selected old examples? We compare two update spaces at equal weight displacement. On handwritten digits, replacing one of eight protected images reverses the optimal new training loss ranking in 2,337 of 8,960 comparisons at distance 0.2. Across reversals, the smaller of the two winning margins has median 0.00257 nat. The median relative margin is 9.4\%. For linear update spaces, affine scores and convex loss we bound the gain difference throughout an interval. A three-line test identifies 1,676 persistent reversals over \([0.2,1.0]\). Adaptive numerical checks raise the total to 2,011. The comparisons share 40 fitted models. In 153 reversals both margins exceed 0.01 nat throughout. All 153 retain the cross-entropy ordering on held-out images at five distances, but only six retain a strict accuracy advantage at every comparison. On Qwen3-8B, a limit on target-token log-probability drift can hold on protected articles and fail on unseen ones.
\end{abstract}

\section{Introduction}
Learning a new task can change weights that earlier predictions rely on. A continual learner can guard against forgetting by preserving its predictions on selected old examples. Which examples should it keep, and which weights should it change?\footnote{OpenAI Codex assisted with mathematical drafting, experiments, verification and revision.}

Replacing one old example can reverse which weights are best to update. Two training runs alone cannot establish this claim because a better optimizer might close the gap. We ask how far any update could reduce the new training loss, starting from the same model, preserving the same scores and moving the weights the same distance. We call the largest possible decrease the model's \emph{learning capacity} for the new task.

\textbf{Learning to read handwritten digits.} Consider a classifier that looks at a handwritten digit and predicts whether it is odd. It first learns from images of \(0\) (even) and \(1\) (odd). Later it receives images of \(2\) (even) and \(3\) (odd). The new shapes are unfamiliar, but the meaning of the classifier's output stays the same. It still estimates the probability that the digit is odd.

We want the classifier to learn from the new images while keeping its scores on selected old images exactly fixed. A score determines a probability. Two updates may both leave an old image classified as even, yet only one may preserve the probability the model originally assigned to it.

\textbf{Two ways to update the classifier.} The classifier combines 24 fixed image features using 24 weights. Arrange the weights in twelve pairs. We can adjust just the first weight of each pair (\emph{alternate}), or move both weights in each pair by the same amount (\emph{tied}). The set of weight changes each rule permits is its \emph{update space}. Both spaces have twelve independent directions.

We have 32 old images of \(0\) and 32 of \(1\) to choose from. In this example, preserving all 64 scores forces every weight to stay fixed under either rule. We therefore protect four images of each digit. Their eight scores impose eight independent conditions, leaving four degrees of freedom in each space. Does it matter \emph{which} four images of each digit we choose?

\begin{figure}[!htbp]\centering
\includegraphics[width=\linewidth]{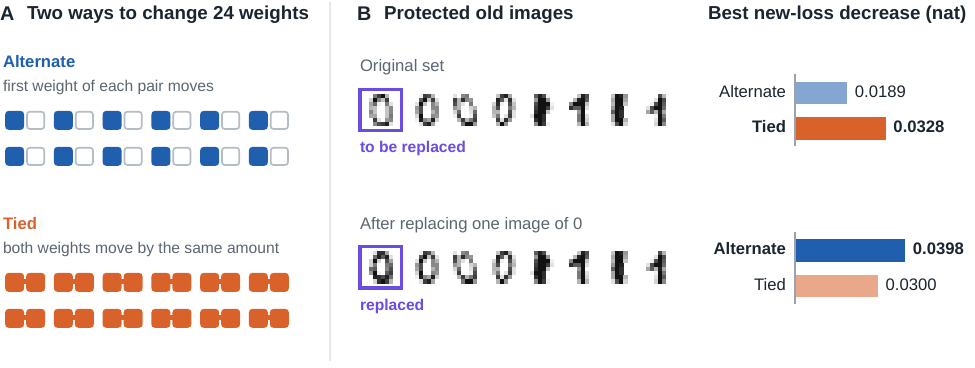}
\caption{A selected example. It was chosen after inspecting the comparisons and is below the 0.01 nat interval-margin threshold on the replacement side. \textbf{A}~The two update rules. Filled squares are weights that may move, and a link means both weights of the pair move by the same amount. \textbf{B}~The old images whose scores must stay fixed. Only the framed zero changes between rows. Each bar gives the largest achievable decrease in mean training loss on images of \(2\) and \(3\) when the weights move a Euclidean distance of 0.2. The darker bar is the winner.}\label{fig:zero}
\end{figure}

\textbf{Replacing a single old image.} We compare the two ways of updating the weights, then repeat the comparison from the original classifier after replacing one image of \(0\) with another. The other seven images and all the new training data stay fixed. Figure~\ref{fig:zero} shows the result.

With the first zero, tying permits a 74\% larger loss decrease than moving alternate weights. With the second zero, moving alternate weights permits a 33\% larger decrease than tying. The two choices have exactly the same number of free directions in both rows. Yet the winner changes.

\textbf{Why can two images of the same digit have different effects?} The classifier correctly calls both zeros even. It estimates a 12.3\% chance that the first digit is odd and a 15.3\% chance that the second is odd. Replacing the image changes which of these predictions the next update must preserve.

To see why the two constraints differ, consider increasing one weight and decreasing another. The classifier adds up the weighted features of each image. If the two changes exactly cancel on one image, its score stays fixed. The other image can activate those features in different proportions. An update that helps distinguish the new digits can therefore preserve the first zero's score while changing the second's. Each zero removes one direction from each set of allowed updates. What matters is how useful that direction would have been for the new task.

\textbf{What can we prove about the winner?} A single feasible step can beat an upper bound on every step in its rival space. For affine scores and convex loss, losses and gradients at two distances can sometimes certify the same ordering at every distance between them. Section~4 constructs the bounds and explains when the test leaves the answer open.

We selected Figure~\ref{fig:zero} to illustrate a reversal that persists at every distance from 0.2 to 1.0. Across 40 combinations of tasks and random seeds, we tried every same-class replacement in each fixed pool. The winner changed in 2,337 of 8,960 comparisons at distance 0.2. A fixed-direction test settles 1,676 persistent reversals. Refining the bounds on smaller intervals raises this to 2,011 (22.4\% of all replacements) in floating-point calculations. These counts describe overlapping comparisons on the same classifiers and images.

The implication for continual learning is that selecting examples for memory can also determine which weights are most useful to train. The guarantee applies to the selected scores. We separately check whether the winning updates also work on unseen images.

Sections~3--5 derive and test the ranking certificate. Section~6 diagnoses optimizer and prediction errors. Section~7 compares selected language-model updates.

\section{Related work}

\textbf{Which old examples should constrain learning?}
Orthogonal Gradient Descent protects linearized outputs \citep{R8,R21}. GPM uses activation subspaces \citep{R13}, while GEM and A-GEM constrain changes in episodic losses \citep{R14,R15}. Other approaches constrain previous solution sets \citep{R9}, quantify the price of relaxing task constraints \citep{R10}, or analyze overlap between tasks \citep{R34}. Closest to our example, \citet{R37} choose memory samples to approximate a larger feasible region. We hold the new task fixed and ask whether a change in that region switches the preferred update space.

\textbf{Representations and optimization.}
The Categorical Atlas \citep{R19} defines the map from trainable states to weights and the operator governing output evolution. These constructions describe instantaneous training dynamics. We compare attainable finite improvements under a separate protection requirement. Different optimizer rates can explain some benefits of changing low-rank factors \citep{R5}. We therefore compare feasible spaces at common weight cost. Factor alignment can also change the interpolation path between adapters \citep{R35}.

\textbf{When can a comparison be certified?}
Our ranking result uses the S-lemma \citep{R36} and the supporting planes behind Frank--Wolfe bounds \citep{R33}. Chords and tangents are classical tools for approximation \citep{R39}. Related work gives uniform guarantees along regularization paths and on parameter grids \citep{R38,R40}. We need only the sign of a difference. We bound one space using a single feasible direction and the other using all its feasible steps. This avoids reconstructing either optimal path.

\section{Why one old image changes the available directions}

\subsection{Two ways to change the same classifier}
Let \(x\) be the 24 features of a digit and let \(b+x^\top\theta\) be its score before the logistic function. We freeze \(b\) and start with the same weights \(\theta_0\). Write \(z_j\) for one of twelve adjustable numbers. In pair \(j\), the two implementations add
\[
 \underbrace{(z_j,0)}_{\text{alternate (A)}}\qquad\text{or}\qquad
 \underbrace{(z_j/\sqrt2,z_j/\sqrt2)}_{\text{tied (B)}}.
\]
The normalization makes the length of either change equal to \(|z_j|\). Both classifiers give exactly the same scores at \(z=0\). Yet only A can change the first weight of a pair while leaving its neighbor fixed.

Here A and B describe which changes we allow within the same classifier. We call the rule taking adjustable numbers to model weights the \emph{realization map} \(\theta=\rho(z)\). We use \emph{native weights} for the entries of \(\theta\) that actually multiply the features. For the classifier, \(\rho(z)=\theta_0+Jz\), where the columns of \(J\) are the twelve changes just described. For a smooth nonlinear map the derivative \(J=D\rho(z)\) plays this role locally.

\subsection{Which changes preserve the old scores?}
Stack the protected images' feature rows in a matrix \(A_{\rm old}\). A change \(\delta=Jz\) in weights changes the scores by \(A_{\rm old}\delta\). To preserve them all, the change must belong to two spaces at once,
\[
 \mathcal T=J\ker(A_{\rm old}J)
 =\underbrace{\operatorname{Im}J}_{\text{allowed by the update rule}}
 \ \cap\ \underbrace{\ker A_{\rm old}}_{\text{keep the selected scores fixed}} .\tag{1}
\]
An update space specifies the weight changes we allow. An optimizer chooses a particular change from that space. In the classifier, the score equations are linear in the change, so (1) holds for steps of any length. With nonlinear scores the same calculation describes only first-order preservation.

Let \(g\) be the gradient of the new training loss in the original weights. If \(P\) projects orthogonally onto \(\mathcal T\), only the component \(Pg\) can affect the loss to first order. For \(\mathcal T\ne\{0\}\) the largest initial decrease per unit distance is the \emph{projected slope} \(\|Pg\|\). A zero-dimensional space has no unit direction.

\subsection{What did the eighth image remove?}
First protect just the seven unchanged images in Figure~\ref{fig:zero}. Each implementation now has five free directions. Within either one, let \(P\) be the projector after those seven constraints. The eighth image, with features \(x\), rules out the direction \(u=Px/\|Px\|\) when \(Px\ne0\). The new projector and the slope satisfy
\[
 P_{\rm eight}=P-uu^\top,\qquad
 \|P_{\rm eight}g\|^2=\|Pg\|^2-\underbrace{(g^\top u)^2}_{\text{cost of protecting this image}} .\tag{2}
\]
If \(Px=0\), its score is already protected. Otherwise the image removes exactly one dimension. How much that dimension matters depends on its alignment with the new gradient.

\begin{center}\small
\begin{tabular}{@{}lrrr@{}}\toprule
&\multicolumn{3}{c}{Projected slope on the new task}\\
\cmidrule(l){2-4}
Update space & Seven common images & Add first zero & Add second zero\\\midrule
Alternate & 0.2212 & 0.0947 & \textbf{0.2004}\\
Tied & 0.1697 & \textbf{0.1648} & 0.1505\\\bottomrule
\end{tabular}
\end{center}

Both right columns start from the same seven images. Relative to that baseline, the first zero removes 81.7\% of the \emph{squared projected slope} for alternate and 5.7\% for tied. The second removes 17.9\% and 21.3\%, respectively. These percentages describe the initial gradient. Figure~\ref{fig:zero} measures actual loss reductions.

Can we trust the slopes at distance 0.2? Curvature can change the answer. We use convexity to bound the gain after the weights have moved.

\section{Which update space can learn more at the same cost?}
\subsection{A comparison no optimizer can overturn}\label{matched}
We now put the comparison in Figure~\ref{fig:zero} into mathematical form. Both update spaces must move the actual weights by the same distance \(s>0\). Write \(S\) for the selected old inputs, \(Q_S\) for their scores, \(\mathcal D_i\) for the weight changes allowed by implementation \(i\), and \(G(\delta)=L(\theta)-L(\theta+\delta)\) for the new loss decrease. Define
\[
 W_i(S;s,t)=\sup_{\delta\in\mathcal D_i}\{G(\delta):
 \|\delta\|=s,\ \|Q_S(\theta+\delta)-Q_S(\theta)\|\le \sqrt{|S|}\,t\}.\tag{3}
\]
Here \(t\) limits the root mean squared (RMS) score change. We set \(t=0\) for the main comparison. An empty feasible set gives value \(-\infty\). With exact affine protection and a zero-dimensional protected space this happens at every positive distance. The ball version (\(\|\delta\|\le s\)) still allows zero. If the space is nonzero but \(Pg=0\), convexity gives zero optimal ball gain and a forced step can lose. Both values depend only on the allowed weight changes and their costs for the given loss and scores.

\textbf{An example with numbers.} At \(s=0.2\), consider just one step in each space along the projected negative gradient. The table shows a feasible gain for the better step and an upper bound for \emph{every} step in the competing space. Values are in nats, rounded outward.
\begin{center}\small
\begin{tabular}{@{}lll@{}}\toprule
Old scores fixed & One achievable gain & Upper bound on every rival step\\\midrule
Original eight & Tied \(\ge 0.03278\) & Alternate \(\le 0.01895\)\\
After replacing the zero & Alternate \(\ge 0.03977\) & Tied \(\le 0.03011\)\\\bottomrule
\end{tabular}
\end{center}
For example, alternate starts with projected slope \(0.0947\) under the first zero. Convexity puts the loss above its tangent plane. On that plane, multiplying the unrounded slope by 0.2 gives an upper bound below 0.01895 nat. Tied already saves more with one step. The second zero reverses the inequality. Neither optimum needs to be computed to reach these conclusions.

\subsection{Main theorem on the ordering of update spaces}
There are three questions. Could the two sets of old scores favor opposite spaces for \emph{some} task? Can we settle the comparison for \emph{this} task? And how far can we change the step length without changing the answer?

\textbf{Main theorem (Ranking under exact protection).}
Let the two update spaces \(\mathcal D_A,\mathcal D_B\) be linear. Assume the old scores are affine on the weight ball under consideration and require exact preservation (\(t=0\)). For either set of old inputs, here denoted by \(S\), let \(P_{i,S}\) project orthogonally onto the nonzero space \(\mathcal D_i\cap\ker DQ_S(\theta)\). Put \(g=\nabla L(\theta)\), \(k_{i,S}=\|P_{i,S}g\|\), and \(D_S=P_{A,S}-P_{B,S}\).

\emph{(i) Could any linear task reverse the ranking?}
Write \(T\) for a second set. For a linear loss the sign of \(W_A-W_B\) is the sign of \(g^\top D_Sg\). Suppose the two protected spaces have equal dimension within each of \(S,T\) and \(D_S,D_T\ne0\). A single linear loss for which A wins under \(S\) and B wins under \(T\) exists exactly when \(D_T\) is not a positive scalar multiple of \(D_S\).

\emph{(ii) Does the specified task reverse it?}
For a differentiable convex new loss, take \(v_{i,S}=-P_{i,S}g/k_{i,S}\) when \(k_{i,S}>0\), and any protected unit direction otherwise. For either distance convention,
\[
 \underbrace{G(sv_{i,S})}_{\text{one feasible step}}\le
 \underbrace{W_i(S;s,0)}_{\text{best allowed gain}}\le
 \underbrace{s k_{i,S}}_{\text{tangent plane at the start}} .\tag{4}
\]
If the continuous second derivative along the segment is bounded above by \(M_{i,S}\), the feasible gain is at least \(sk_{i,S}-M_{i,S}s^2/2\). Thus a sufficient test for opposite winners, even before measuring trial losses, is
\[
 k_{A,S}-k_{B,S}>sM_{A,S}/2,\qquad
 k_{B,T}-k_{A,T}>sM_{B,T}/2. \tag{4a}
\]

\emph{(iii) Can we certify one ordering for every distance in an interval?}
Assume (ii) holds up to distance \(b\). For each space fix one protected unit direction \(v_i\) and use that \emph{same direction} at \(0<a<b\). Suppress \(S\) and put \(d_{ir}=rv_i\), \(g_{ir}=\nabla L(\theta+d_{ir})\). Draw a straight line between the gains at the two ends. For the rival, construct upper bounds from the start and the two trial steps,
\[
\begin{aligned}
 C_i(s)&=\frac{b-s}{b-a}G(d_{ia})+\frac{s-a}{b-a}G(d_{ib}),\\
 U_{ir}(s)&=G(d_{ir})+g_{ir}^{\top}d_{ir}+s\|P_{i,S}g_{ir}\|,\qquad r\in\{0,a,b\}.
\end{aligned}\tag{4b}
\]
For either distance convention \(C_i(s)\le W_i(S;s,0)\le\min_r U_{ir}(s)\) throughout \([a,b]\). A wins throughout if
\[
 C_A(s)>\min_r U_{Br}(s) \tag{4c}
\]
at the endpoints and every in-range intersection of two nonparallel upper lines. This requires at most five scalar comparisons per proposed winner and set. Proving the opposite order under \(T\) establishes a reversal for every distance in the interval.

\textbf{What the test needs.} For each space and set, evaluate the loss and gradient at both trial steps. The starting loss and gradient are shared. These measurements are sufficient to construct the bounds. If the bounds overlap, the test gives no verdict. The true optima may still differ.

\emph{Why this works.} Along the fixed direction, gain is concave, so its chord is a lower bound. A supporting plane at a rival trial step bounds the gain of any rival step \(\delta\) by \(G(d_{ir})+g_{ir}^\top(d_{ir}-\delta)\). Maximizing this expression gives \(U_{ir}\). Between intersections the difference in (4c) is linear, so checking the ends of each piece suffices. Appendix~\ref{app:proof} proves the remaining claims and shows when several lines help.

\subsection{Why the two zeros give opposite winners throughout the interval}
Here a single upper line from the gradient at 0.2 suffices. At every distance shown, tying wins by more than 0.0138 nat with the first zero. With the second, alternate wins by more than 0.0098 nat.

\begin{figure}[!htbp]\centering
\includegraphics[width=\linewidth]{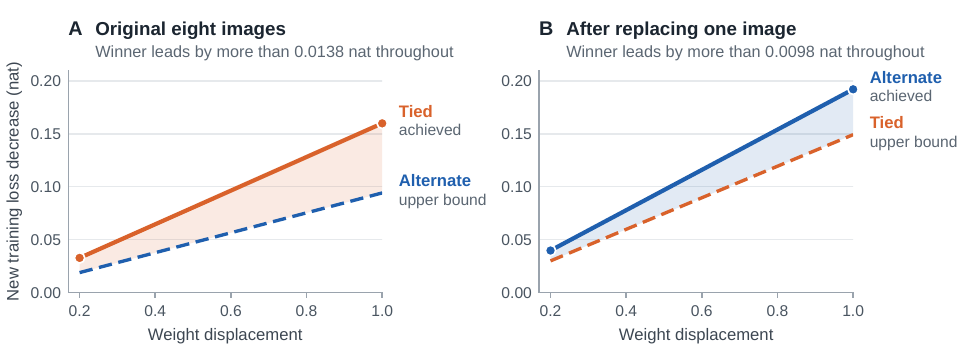}
\caption{Why the opening result holds between measurements. The solid line joins two gains achieved along one direction. The winner can achieve at least this much. The dashed line bounds every competing step from above using the rival gradient at 0.2. The shaded gap stays positive even as the winner switches from tied to alternate across panels.}\label{fig:lines}
\end{figure}

\textbf{Why not just compare the winners at the endpoints?} Two optimal gains can cross twice. For example, Appendix~\ref{app:proof} constructs a convex task with optimal difference \(s(s-0.4)(s-0.8)\). A wins at 0.2 and 1.0 but loses at 0.6. The simpler valid test in Figure~\ref{fig:lines} uses one rival line at both endpoints, \(U_{Aa}\) on the left and \(U_{Ba}\) on the right. If it passes, linearity gives the entire interval. If the bounds overlap, the ranking remains unknown. We next measure how often the extra lines resolve that uncertainty.

\subsection{Using the comparison}
Let the columns of \(E\) form an orthonormal basis of one update space. Given the \(n\times d\) restricted Jacobian \(J=DQ_S(\theta)E\), compute an orthonormal basis \(Q\) for its row space by thin SVD or rank-revealing QR of \(J^\top\). For \(x=E^\top g\), the protected projection is \(E(x-Q(Q^\top x))\). The factorization costs \(O(nd\min\{n,d\})\) arithmetic operations. This excludes forming \(J\), applying \(E\) and evaluating the model. Writing an explicit dense nullspace basis would itself require \(d(d-\operatorname{rank}J)\) entries.

For two spaces and two protected sets, share the initial loss and gradient, factor four restricted Jacobians and evaluate eight trial losses and gradients. Compare the chord with the rival lines at endpoints and crossings. Overlap leaves the ranking open. Another gradient or a subdivision may resolve it. These costs exclude fitting the model and choosing spaces or examples. Held-out data assess transfer.

\needspace{16\baselineskip}
\section{Changing one protected digit}\label{digits}
We compare the best attainable training gains, bounding the numerical optimum for each space separately. Given the same old classifier and the same new data, does it matter which particular examples stand for the old task? We change one example while keeping its class, the number of constraints and the distance moved fixed.

\subsection{How often does the winner change?}
We use 1,797 handwritten digits from the scikit-learn copy of the UCI optical digits data \citep{R23}. The classifier always predicts whether the digit is odd. Each task presents a different pair of digits. We move from \(0/1\) to \(2/3\), then consider \(2/3\) to \(4/5\), and so on through \(8/9\) to \(0/1\). Each transition starts from its own fitted classifier. For each of eight seeds we draw 24 random tanh features, reserve 110 images per class for fitting and test on the rest. These are internal image splits within the UCI test partition. They do not establish transfer to new writers. We fit a logistic readout on the old task, freeze the intercept, and compare alternate (A) and tied (B) updates by the decrease in mean new training cross-entropy.

Each of the 40 settings has 32 candidate anchors per old class. Preserving all 64 scores leaves neither space a nonzero step. We start with the first four per class. Each of the eight positions admits 28 replacements of its own class. Returning to the original set each time gives \(40\times8\times28=8{,}960\) comparisons. They share starting sets, images and tasks. All sets leave four free directions per space. For each replacement, part (i) permits a reversal for some linear loss, potentially different for every pair.

\begin{figure}[!htbp]\centering
\includegraphics[width=\linewidth]{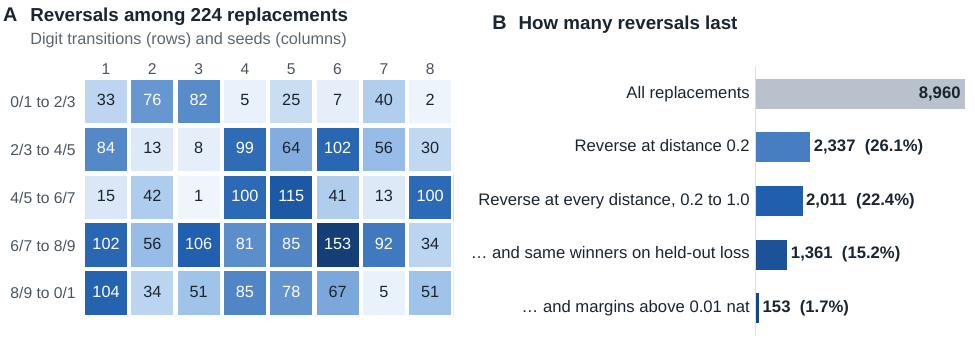}
\caption{How often the winner changes, and how often the change lasts. \textbf{A}~Reversals at distance 0.2 among the 224 single replacements in each of the 40 settings. The counts range from 1 to 153. \textbf{B}~Each bar counts a subset of the one above it, out of 8,960 replacements. The third row uses the adaptive check in Section~\ref{sec:cost}. The fourth requires the same winners in new test cross-entropy at all five distances. The last also requires both training margins to exceed 0.01 nat throughout.}\label{fig:howoften}
\end{figure}

\textbf{For the actual task}, a reversal means that A achieves a larger optimal gain on one set and B on the other at the same distance. At 0.2 we find 2,337 reversals (26.08\%). For each reversal we take the smaller absolute gain gap before and after replacement. For a relative margin, first divide each gap by the larger gain on its set. The medians are 0.00257 nat and 9.4\%. At 1.0 we find 2,256 reversals (25.18\%). The similar totals conceal 565 changes of answer. Of the replacements, 2,014 reverse at both distances, 323 only at 0.2 and 242 only at 1.0. Just 21 of the 565 changes have all four winning margins above 0.001 nat. None clears 0.01 everywhere. Figure~\ref{fig:howoften} shows how reversals vary across settings and how many remain under stricter requirements.

\begin{figure}[!htbp]\centering
\includegraphics[width=\linewidth]{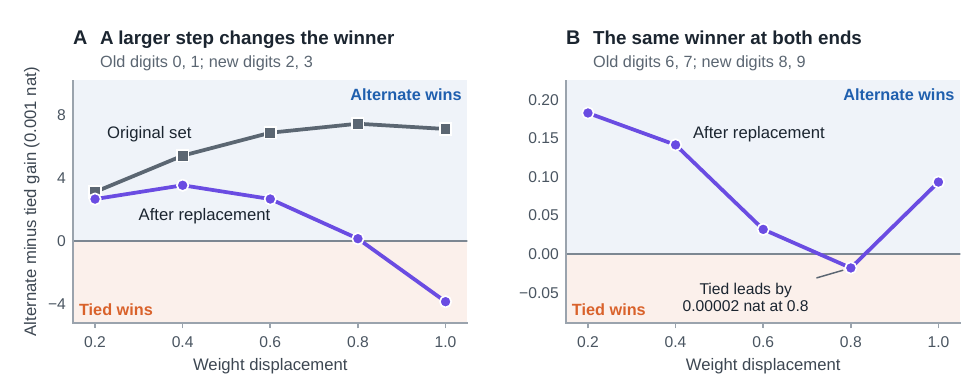}
\caption{Each point compares the two optimal training gains. Above zero, alternate wins. Below zero, tied wins. \textbf{A}~Replacing a zero changes the winner only at larger distances. \textbf{B}~After replacing a seven, alternate wins at both ends but loses at 0.8. The original set favors tied throughout the five measurements and falls outside the plot. Scales differ. Lines connect measured points.}\label{fig:spaces}
\end{figure}

The crossing in Figure~\ref{fig:spaces}B is real but small. Among 8,340 comparisons where each set has the same winner at both ends, this is the only one with a different winner at an interior measurement. The advantage at 0.8 is \(1.83\times10^{-5}\) nat. The mathematical possibility of a hidden crossing matters for a guarantee. We found little evidence that such crossings are common.

\subsection{How much computation does the comparison need?}\label{sec:cost}
For one distance, we first compare the curvature bound (4a) with the rival slope. Logistic loss gives \(M_i=\|Xv_i\|^2/(4m)\) for \(m\) new feature rows \(X\), since logistic variance never exceeds \(1/4\). We next measure the actual projected gain. Finally we take an extra gradient at that step to tighten the upper bound using (4b). At each stage both sets must have a winning margin above \(10^{-8}\) nat. Otherwise we defer the comparison. We ran all stages and checked them against separately computed optima (Appendix~\ref{app:replace}).

\begin{table}[!htbp]\centering\small
\caption{Does the replacement reverse the optimal ranking? Wrong counts errors in reversal status among 8,960 pairs. Only the last three rules defer. Midpoints use the same information as the last rule.}\label{tab:stages}
\begin{tabular}{@{}lrrrr@{}}\toprule
&\multicolumn{2}{c}{Distance 0.2}&\multicolumn{2}{c}{Distance 1.0}\\
\cmidrule(lr){2-3}\cmidrule(l){4-5}
Rule & Wrong & Deferred & Wrong & Deferred\\\midrule
Projected slope &49&0&600&0\\
Directional quadratic approximation &2&0&63&0\\
Observed projected gain &1&0&50&0\\
Midpoint of refined bounds &0&0&18&0\\\midrule
Curvature bound (4a)&0&1,122&0&4,414\\
Measured gain against slope bound&0&712&0&2,768\\
Additional gradient (4b)&0&3&0&149\\\bottomrule
\end{tabular}
\end{table}

A rule forced to choose can also perform well. At 0.2 the midpoint makes no errors. At 1.0 its 18 errors all fall among the 149 comparisons deferred by the bounds. The largest loss from choosing by midpoint is below 0.000894 nat. The projected slope is less reliable. At 1.0 it misidentifies at least one winner in 662 pairs. In 62 both winners are wrong, leaving the reversal status correct. Two starting sets account for 386 of the 600 status errors. The refined bounds resolve both endpoints in 518 of the 565 cases that change status.

\textbf{What do the extra gradients buy over a whole interval?} We keep each projected direction fixed and use its gains at 0.2 and 1.0 to form the chord. The first four rows of Table~\ref{tab:interval} vary the rival bound. A comparison counts as resolved only when each set has one certified winner throughout.

\begin{table}[!htbp]\centering\small
\caption{Ordering over \([0.2,1.0]\) for 8,960 pairs. Resolved means each set has a fixed winner. Reversals require opposite winners. The last column requires both training gaps above 0.01 nat throughout.}\label{tab:interval}
\begin{tabular}{@{}lrrr@{}}\toprule
Interval test & Resolved & Reversals & Above 0.01\\\midrule
Initial gradient alone &6,192&1,231&139\\
One gradient at 0.2 &7,165&1,616&153\\
Best single line for the interval &7,167&1,617&153\\
Minimum of three lines (4c) &7,320&1,676&153\\
Further subdivision at 0.6 &8,167&1,926&153\\\midrule
Adaptive midpoint optimization &8,339&2,011&153\\\bottomrule
\end{tabular}
\end{table}

Three lines resolve 155 more pairs than the single line at 0.2, including 60 more reversals. All 153 large-margin reversals already pass the single-line test. Splitting once adds 250 reversals to the three-line count.

\textbf{How many reversals persist?} We define persistence as one strict winner before replacement and the opposite strict winner after it, each fixed throughout the interval. Of the 2,014 pairs that reverse at both endpoints, two exchange the identities of both winners. Continuity forces ties. A third fails at 0.8 (Figure~\ref{fig:spaces}B). This leaves at most 2,011 candidates.

To check these candidates we solve both problems numerically at the midpoint, use the winner's direction for a chord, and bound its rival by the midpoint tangent. If the lines fail to separate, we bisect and repeat. This more expensive retrospective check covers all 2,011 candidates (22.4\% of 8,960). Another 6,328 pairs keep the same winner on both sets. Appendix~\ref{app:heldout} gives the floating-point checks and tolerances.

\textbf{Locating a change.} In Figure~\ref{fig:spaces}A the original set favors A throughout. After replacement, the endpoint data certify A on \([0.2,0.32]\) and B on \([0.95,1]\). Maximizing the continuous gain over a fixed compact unit sphere scaled by \(s\) gives a continuous optimum. There must be a tie between the two intervals.

\subsection{Do the winners still win on unseen images?}
We evaluate the training-optimal steps on held-out images at \(0.2,0.4,0.6,0.8,1.0\). The new test cross-entropy ordering agrees on both sets at all five distances for 1,361 of 2,011 persistent reversals (67.7\%). This includes 1,191 of 1,676 found by three lines (71.1\%) and 170 of the additional 335 (50.7\%). The full-interval bounds concern training loss alone.

\textbf{Loss and classification accuracy.} All 153 large-margin pairs retain both new test loss rankings at every measurement. In 110 the test gaps also exceed 0.01 nat each time. Only six pairs have strictly higher new test accuracy for the training winner in all ten comparisons. Ties are common.

\textbf{What happened to the old task?} After replacement, in 126 of the 153 cases the training winner changes held-out old logits more in RMS than its rival at all five distances. It has higher old loss than the rival throughout the five measurements in 99. Of those, 65 also have higher old loss than the initial model at all five and eight improve on the initial model at all five. Both updates preserve the selected eight scores.

The 153 cases come from just 12 settings, including 52 from one setting. We therefore redrew balanced starting sets and substitutions from the same pools. Among 5,120 new draws the three-line test certified 758 reversals, including 100 above 0.01 across 27 settings. All 100 retained the new test cross-entropy ordering and 69 retained the margin. The winning update had greater old drift in 66 and higher old loss in 53. These retrospective checks share models and test images (Appendix~\ref{app:heldout}).

\subsection{Other update spaces and more features}
We repeated 60 balanced same-class substitutions in each of the 40 settings at distance 0.2. The first four rows of Table~\ref{tab:robustness} share substitutions and the original classifiers. The wider maps keep the archived fitting and test indices, refit the same regularized old objective, and increase the number of protected examples in proportion. Each new set is drawn from the old pools. These are retrospective sensitivity checks on overlapping tasks.

\begin{table}[!htbp]\centering\small
\caption{Other update spaces and wider feature maps, 2,400 comparisons per row. Margin is the smaller optimal gain difference across the two protection sets. Relative margin divides each difference by the larger gain in its set, then takes the smaller ratio. Medians condition on reversals.}\label{tab:robustness}
\begin{tabular}{@{}lrrr@{}}\toprule
Update spaces and features & Reversals & Rate & Relative margin\\\midrule
Alternate / tied, 24 &544&22.7\%&9.2\%\\
Two random spaces, 24 &520&21.7\%&8.9\%\\
Alternate / other half, 24 &489&20.4\%&9.9\%\\
Tied / opposite-sign tied, 24 &558&23.2\%&8.9\%\\
Alternate / tied, 48 &453&18.9\%&5.5\%\\
Alternate / tied, 96 &332&13.8\%&2.8\%\\\bottomrule
\end{tabular}
\end{table}

The effect appears for all four pairs of update spaces. The relative margins shrink in the wider maps. Width and protection count vary together, so the experiment cannot isolate a width effect. Replacing one of 32 scores is a smaller intervention than replacing one of eight. Appendix~\ref{app:sensitivity} gives the protocol and numerical checks.

\section{Can a poor training run hide a good representation?}
We return to the digit data, now protecting all 64 scores with positive tolerance. With the two spaces from Figure~\ref{fig:zero}, RMS limits \(t=0.01,0.10,0.50,1.00\) and fixed distance \(s=2t\), alternate wins 73 of 160 comparisons and tying wins 87. Only 88 pairs also meet the limit on held-out old images. Each implementation wins some comparisons.

To test a local gain prediction, we next allow all 25 coefficients, including the intercept, to move and drop the fixed step length. Without protection, 60 gradient steps in the coordinates below reduce new test loss by a median 0.9393 nat. Old test loss rises in all 40 runs, by a median 0.0928 nat, and old accuracy falls by a median 4.29 percentage points. The same pattern holds in the original coordinates (Appendix~\ref{app:solver}).

\textbf{Measuring distance by the drift it causes.} Let \(O\) be the old anchor feature matrix and \(H=O^\top O/64\). The smallest eigenvalue of \(H\) across runs was \(2.99\times10^{-5}\). In the displacement coordinates \(v=H^{1/2}z\), the RMS logit change is \(\|v\|\) and the risk is \(\|v\|^2/2\). We specify \(t=\sqrt{2\tau}\), the allowed root mean squared logit change, and take the locality ball large enough to contain the ellipsoid. Before any update, the predicted decrease in new training loss \(f(v)\) is \(P=t\|\nabla f(0)\|=t\kappa\). Here \(\kappa=\sqrt{g^\top H^{-1}g}\), where \(g\) is the new gradient in readout weights. This transformation measures all methods in the same output geometry.

\textbf{A check on the optimum.} Define \(V(t)=f(0)-\min_{\|u\|\le t}f(u)\). For any feasible \(v\), set \(D(v)=f(0)-f(v)\). Convexity gives
\[
 D(v)\ \le\ V(t)\ \le\
 \min\{P,\ D(v)+\nabla f(v)^\top v+t\|\nabla f(v)\|\}. \tag{5}\label{eq:optimum}
\]
Indeed, minimizing the affine minorant of \(f\) at \(v\) on the ball gives the second upper bound. Applying the same argument at zero gives \(P\). Thus an achieved decrease below \(0.9P\) alone is inconclusive. An upper bound below \(0.9P\) rules out an accurate prediction even if the optimizer were improved. These supporting planes give a finite-budget check for this convex readout.

\textbf{Testing the prediction at four budgets.}
Projected gradient descent projects each proposal onto the closed ball. An iterate can lie in its interior. The penalty and primal--dual runs use the same drift function, with radial projection at return if needed. Each uses 60 full new-training gradients after common preprocessing. We also evaluate the single linearized step \(-t\nabla f(0)/\kappa\). Appendix~\ref{app:digits} specifies costs, updates, endpoint repairs and the complete comparison.

\begin{table}[!htbp]
\centering
\caption{Predicted and achieved new training loss decrease in nats. Each gain is a median over 40 runs. The last two columns classify the optimum using (\ref{eq:optimum}) at the projected endpoint. They count runs within 10\% of the prediction and runs provably below that band, subject to numerical precision.}
\label{tab:prediction}
\small
\begin{tabular}{@{}rrrrrrrr@{}}
\toprule
\(t\)&Prediction&One step&Projected&Penalty&Primal--dual&Within&Below\\
\midrule
0.01&0.0235&0.0232&0.0232&0.0227&0.0010&40&0\\
0.10&0.2350&0.2061&0.2085&0.1764&0.2085&19&21\\
0.50&1.1749&0.6078&0.7289&0.5113&0.7288&0&40\\
1.00&2.3499&0.6102&0.8889&0.6413&0.8889&0&40\\
\bottomrule
\end{tabular}
\end{table}

Figure~\ref{fig:digits} shows individual intervals. At \(t=0.01\), all 40 optima lie within the band. The single step reaches a median 98.92\% of the prediction. The primal--dual run reaches just 4.27\%. Changing only the initial multiplier from zero to \(\kappa/t\) raises that median to 98.93\% and the number of returned gains within 10\% from three to 40 (Appendix~\ref{app:digits}). This retrospective control identifies a sensitivity to initialization. At \(t=0.50\), every upper bound is below 87.7\% of its prediction. Improving the optimizer cannot close that gap.

\textbf{A diagnostic before iterative search.} The single linearized step and one additional gradient already settle all 40 comparisons at \(t=0.01\). At \(t=0.10\) they establish agreement in 17 and overprediction in 21, leaving two unresolved. At \(t=0.50\) they rule out agreement in 30. Applying the same test at the projected endpoint resolves the remaining cases. At \(t=1\) the one-step bound rejects agreement in 27 cases. These are retrospective checks. They use no iterations beyond the initial candidate and require a second gradient to test its upper bound.

\textbf{Ranking and transfer.} As a descriptive check, we average predictions and projected gains over seeds within each of the five transitions. Spearman correlations across those five means are \(1.0,0.9,0.8,0.3\) in increasing budget order. For the unweighted native gradient norm the values are \(0.1,0.5,0.6,0.9\). These five means favor the simpler comparator at the largest budget. The projected solver uses the same whitening as the coefficient, which favors agreement on short steps. An independent solver recovers the same ordering for the optima (Appendix~\ref{app:solver}). At \(t=0.50\), median new test loss decreases by 0.6487 under projection while old test loss increases by 0.0181. The corresponding changes under the penalty are a decrease of 0.4651 and an increase of 0.0052. Feasibility on the anchors allows both outcomes. The prediction concerns only the new training objective.

\section{What can we test on Qwen3-8B?}\label{sec:language}
For Qwen3-8B \citep{R32} we compare selected steps. Does a larger gain on the fitting articles carry over to new articles? Do both steps respect the same limit on changes to old target-token log probabilities?

We freeze the model and train adapters of rank at most eight on the MLP output projections of the last four blocks (524,288 trainable parameters). For two domain transitions in 20 Newsgroups, three seeds share the same 96 training and 48 test articles per domain. We train on the old domain, then the new one. Loss is mean negative log-likelihood (NLL) in nats per token over the last eight of 64 next-token targets per article.

In the transition from hockey to the X Window System (X11), training on hockey reduces hockey test NLL by 0.12493 on average. Training on X11 gives back 0.08537 and reduces X11 test NLL by 0.05005. All three seeds show both changes, but only 27 of 48 new articles improve after averaging seeds (95\% article-bootstrap interval for mean gain \([-0.007,0.110]\)). In the transition from space to gun politics, the second stage raises old and new test NLL by 0.03344 and 0.03899, respectively.

\subsection{A comparison of selected paths}\label{sec:paths}
Each path uses both trained checkpoints and one signed coefficient per layer, allowing extrapolation. The direct path permits rank 16. The saved-factor, fixed-row and truncated paths have rank at most eight. Appendix~\ref{app:paths} defines the paths and search.

We limit the RMS change in 192 observed target-token log probabilities (24 old training articles, eight positions each, fixed text) to \(t=0.01,0.05,0.20\). This leaves other token probabilities free to change. A feasible uniform scaling of the direct update sets the reference weight displacement. At that distance and half of it, each family gets six proposals. We choose the feasible proposal with the largest NLL reduction on 24 new training articles, then score the choices on the original test set and 24 additional articles per domain.

Direct beats factor on both new samples in all 18 conditions (two transitions, three seeds, three limits) at each distance. At half distance all 72 unconstrained linearized steps pass, both selected paths use under 74\% of the fitting allowance and all 18 pairs pass both old test checks. At half distance on additional articles, direct reduces new NLL by 0.001142 and old NLL by 0.001029 nat per token more than factor on average.

At reference distance all 72 unconstrained linearized steps violate the limit. After selection, direct passes the additional old check in 7 conditions, factor in 9 and both in 7. Despite the drift violations, both reduce mean additional old NLL in all 18 conditions. Direct beats truncation on additional new articles in 14 of 18.

\textbf{Uniform scaling won more unconditional test comparisons.} At reference distance, direct search includes feasible uniform scaling, guaranteeing at least its fitting gain (17 wins, one tie). Direct wins 3 of 18 original and 5 of 18 additional new-sample comparisons, with one tie each. It wins 5 of the 7 additional comparisons where both pass the old check, a retrospective subset entirely from space to gun politics. All six 95\% article intervals for direct minus uniform gain on additional articles include zero (Table~\ref{tab:uniformci}). The best gain over all adapter weights remains unknown.

\begin{figure}[!htbp]\centering
\includegraphics[width=\linewidth]{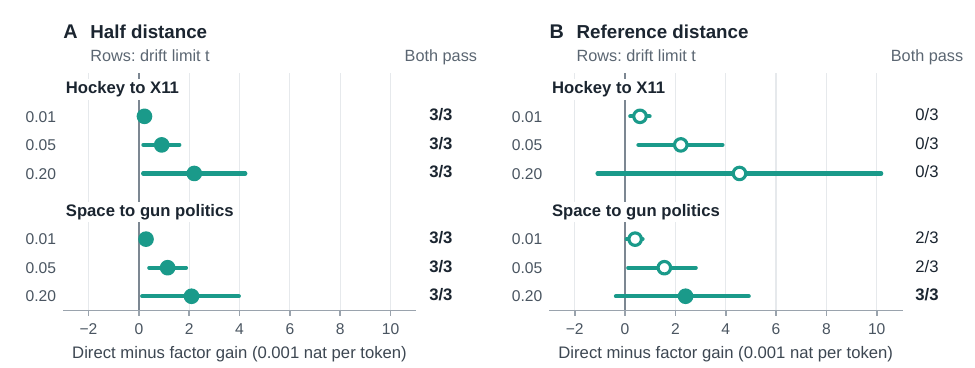}
\caption{Additional articles. Positive differences favor direct over factor interpolation. Bars are pointwise 95\% intervals that resample articles after averaging over seeds. The last column counts seeds where both updates pass the old target-token drift check. Filled markers mean all three do.}\label{fig:matchedtext}
\end{figure}

\section{Conclusion}
Replacing one protected image can change which update space permits the larger reduction in new training loss. The readout starts from the same weights and retains four free directions in each space. What changes is the alignment of those directions with the task. For affine scores and a convex loss, a feasible gain above an upper bound on the rival settles the comparison without relying on the relative quality of two training runs.

On the digit tasks, a chord and one rival gradient at 0.2 identify all 153 reversals with margins above 0.01 nat throughout \([0.2,1.0]\). Three lines identify 1,676 persistent reversals at the smaller decision threshold. Adaptive numerical checks raise the count to 2,011. In 1,361 of these, held-out new loss favors the same choices at all five measurements. Accuracy and old-task performance can give different answers. This evidence comes from small readouts on random features, and the relative margins shrink in the wider maps we tried. We have not tested pretrained features.

These distinctions also matter for adapter training. Reciprocal scalar rescaling of two factors can be matched by separate learning rates under simultaneous plain gradient descent; \citet{R5} study such separate rates for low-rank adapters. That equivalence need not extend to adaptive optimizers. Our Qwen3-8B study compares selected paths. At reference distance, direct search beats uniform scaling in five of 18 comparisons on the additional new articles, and meeting the fitting drift limit can leave substantial target-token drift on other articles.

Our comparison takes the protected examples as given. Choosing them before the next task is known, and deciding when protection transfers beyond them, remain open problems.

\appendix
\section{Handwritten-digit protocol and endpoint checks}
\label{app:digits}
The scikit-learn digits are the 1,797 images from 13 writers in the original UCI test partition \citep{R23}. Our internal image splits are disjoint within a seed. Across seeds, 1,758 indices serve in both training and test roles. We make no writer-disjoint or original UCI benchmark claim.

For each seed 24101 through 24108 a NumPy generator samples a \(64\times24\) standard normal matrix \(W\), then permutes each digit class in order. The first 110 per class form the training pool and the rest are held out. We pair consecutive even and odd classes, use parity as the label and move cyclically to the next pair. Each transition starts from its own old fit. For raw pixel row \(x\) with values in \([0,16]\) the features are \((1,\tanh(xW/64))\). We fit the old readout from zero by Newton steps on mean binary cross-entropy plus \(0.005\|w\|^2/2\), including the intercept. All terminal old gradient norms were below \(10^{-9}\). Anchors are the first 32 training images of each old class. The retention constraint uses the old logits. Class labels determine the balanced anchor selection. The new training loss omits the old regularizer.

For Section 6, write \(Z=X_{\rm new}H^{-1/2}\) for the 220 transformed new feature rows, \(f(v)\) for the cross-entropy at \(w+H^{-1/2}v\), and \(L=\|Z\|_2^2/(4\cdot220)\). The logistic variance bound gives \(\nabla^2 f\preceq LI\). Starting at \(v=0\), all iterative methods use
\[
 v^+=v-\frac{\nabla f(v)+\lambda v}{L+\lambda}.
\]
Free descent sets \(\lambda=0\). Projected descent also sets it to zero and projects every proposal onto the closed radius-\(t\) ball. Across the four budgets, 40, 40, 39 and 28 projected endpoints reach the boundary to relative RMS tolerance \(10^{-9}\). At \(t=1\) the smallest fraction of the allowance used is 39.8\%. The quadratic penalty fixes \(\lambda=\kappa/t\), the derivative of the predicted gain \(\kappa t\) with respect to risk \(\tau=t^2/2\) at \(t>0\). Per unit of RMS allowance \(t\), the predicted slope is \(\kappa\). The primal--dual rule starts at zero multiplier and, after each primal step, sets
\[
 \lambda^+=\max\{0,\lambda+0.1(\kappa/t)(\|v^+\|^2/t^2-1)\}.
\]
No iterate is selected using test scores. Feasibility for penalty and primal--dual runs is imposed at return. Terminal radial contraction for norm excess above \(10^{-10}\) was needed in 0, 17, 19 and 21 primal--dual runs and no penalty runs. All evaluations use the returned points.

\textbf{Why initialization matters.} With \(\lambda_0=0\), the first step has norm \(\kappa/L\), and
\[
 \frac{\lambda_1}{\kappa/t}=0.1\max\{0,(\kappa/(Lt))^2-1\}.
\]
At \(t=0.01\), median first-step length is \(17.12t\) and the median multiplier ratio is 29.21. Each later step reduces that ratio by at most 0.1. More generally, for fixed \(L,\kappa>0\) and a fixed number of steps greater than one, \(\lambda_1=\Theta(t^{-3})\) as \(t\downarrow0\). Each later decrease is at most \(0.1\kappa/t\), so the multiplier stays at least of order \(t^{-3}\). In \(v^+=(Lv-\nabla f(v))/(L+\lambda)\), the numerator stays bounded by induction. Hence the returned displacement is \(O(t^3)\) and \(D(v)/P=O(t^2)\).

A retrospective replay initializes \(\lambda_0=\kappa/t\), keeping all 60 steps and the terminal rule. At \(t=0.01\), three runs need repair, yet all 40 returned gains reach \(0.9P\), up from three (median ratio 98.93\% versus 4.27\%). At the other budgets the counts remain 19, zero and zero. This control assesses returned gains. The optimum classifications use the separate bounds in Table~\ref{tab:prediction}.

\begin{table}[!htbp]
\centering\small
\caption{Median anchor risk, held-out old loss increase and held-out new loss decrease. The risk limit is \(t^2/2\). Units of loss are nats. Positive old changes indicate forgetting. PD denotes the primal--dual update with terminal feasibility repair.}
\label{tab:transfer}
\begin{tabular}{@{}rlrrr@{}}
\toprule
\(t\)&Update&Anchor risk&Old increase&New decrease\\
\midrule
0.01&Projected&0.000050&0.000065&0.02356\\
&Penalty&0.000048&0.000062&0.02244\\
&PD&\(9.15\times10^{-8}\)&0.000002&0.00089\\
0.10&Projected&0.005000&0.001407&0.20345\\
&Penalty&0.003425&0.001009&0.17409\\
&PD&0.005000&0.001407&0.20345\\
0.50&Projected&0.125000&0.018140&0.64866\\
&Penalty&0.034981&0.005233&0.46513\\
&PD&0.125000&0.018139&0.64865\\
1.00&Projected&0.500000&0.059465&0.84515\\
&Penalty&0.071014&0.011225&0.57017\\
&PD&0.500000&0.058487&0.84520\\
\bottomrule
\end{tabular}
\end{table}

The common setup per run forms a \(25\times25\) anchor Gram matrix, takes one eigendecomposition, forms \(Z\), computes its spectral norm and obtains the initial gradient. Each iterative arm then uses 13,200 training example gradient evaluations, plus one full gradient for (\ref{eq:optimum}), one endpoint risk check on 64 anchors and test scoring. The single step uses the shared initial gradient plus the same endpoint checks. The direct cost of projection is a vector norm and optional rescaling per step. The dual rule adds a norm and scalar update. No line searches are used. This equalizes gradient calls while allowing other costs to differ.

All 680 endpoints, including 40 unconstrained runs and 640 budgeted endpoints, are archived with sample indices. A separate computation in native coordinates solves linear systems with \(H\) to recover the coefficient, checks losses and drift, and reconstructs the supporting bound. The minimum distance of a projected endpoint ratio or its supporting upper ratio from the 0.9 cutoff exceeds 0.0024. All reported classifications use floating-point evaluations. The split, methods and budgets were fixed in code before evaluation. The supporting-bound triage and the gradient-norm ranking comparison are exploratory analyses of the resulting endpoints.

\subsection{Which transitions change rank?}
Table~\ref{tab:pairs} gives the five means used in the ranking comparison. Before adaptation, the median across 40 old test losses was 0.0709 nats, and median old test accuracy was 98.60\%. The corresponding median on the new test loss was 1.0798 nats. The change from the 8/9 task to the 0/1 task has the largest mean old-loss increase without protection. It also has the largest mean gain at the two largest allowances under projection, although its initial coefficient ranks second.

\begin{table}[!htbp]
\centering\small
\caption{Transition means across eight split and feature seeds. Each digit pair specifies one binary task. The first numeric column gives the old test loss increase under free descent. The four rightmost columns give projected new training gains at the indicated RMS allowance.}
\label{tab:pairs}
\begin{tabular}{@{}lrrrrrr@{}}
\toprule
Old to new & Free increase & \(\kappa\) & \(0.01\) & \(0.10\) & \(0.50\) & \(1.00\)\\
\midrule
\(01\to23\)&0.1095&2.4057&0.02391&0.2254&0.8211&1.1265\\
\(23\to45\)&0.0683&4.2974&0.04220&0.3595&0.8745&0.9550\\
\(45\to67\)&0.1180&2.4350&0.02401&0.2114&0.6025&0.6991\\
\(67\to89\)&0.0682&1.8070&0.01787&0.1617&0.5396&0.7153\\
\(89\to01\)&0.3868&3.5564&0.03523&0.3173&1.1668&1.6121\\
\bottomrule
\end{tabular}
\end{table}

The first and third transitions have similar coefficients. Their order changes between \(t=0.01\) and \(t=0.10\). This illustrates the sensitivity of rankings based on five means. Ranking here concerns the gains returned by a specified optimizer. Equation (\ref{eq:optimum}) separately addresses the optimum within each run.

\subsection{Sensitivity to the solver and the free-update metric}\label{app:solver}
We repeated all 160 constrained problems in triangular coordinates \(H=R^\top R\) using sequential least squares programming on the unit ball in \(u=Rz/t\). We restored feasibility numerically and applied (\ref{eq:optimum}). The largest interval width divided by the prediction was below \(1.6\times10^{-12}\). At each budget the five intervals for transition means were disjoint. Ranking the optimal gains gave the same correlations as ranking projected gains, including 0.3 for the coefficient and 0.9 for the native gradient norm at the largest budget. This numerical check uses the original five transitions.

The free update in Section 6 uses an anchor-dependent metric. In a separate retrospective control, we used 60 gradient steps in the original readout weights at step size \(4n/\|X_{\rm new}\|_2^2\) with \(n=220\) and the spectral matrix norm. No anchors enter this update. Old test loss again rose in all 40 runs, by a median of 0.2316 nats. Median accuracy fell by 10.71 percentage points. The magnitude of forgetting depends on the chosen update.

\subsection{Upper bounds at equal weight distance}\label{app:matched-digit}
The table in this subsection concerns the earlier comparison with fixed anchor rules. It preceded the single replacements and displacement sweeps in Appendix~\ref{app:replace}. We began with positive drift, then examined the first eight anchors and finally the balanced set. No test losses entered the choice of steps.

For each update support take an orthonormal basis \(S\). For exact retention replace it by an orthonormal basis of its intersection with the nullspace of the eight old feature rows. Set \(\delta=sSx\), \(\|x\|=1\), and write \(F(x)=G(sSx)\). The logistic gain \(F\) is concave. At a computed point \(z\), put \(a=\nabla F(z)\). Under exact protection its upper bound is \(F(z)-a^\top z+\|a\|\), by the supporting plane at \(z\). This tightens (4) whenever the resulting bound is smaller.

For positive drift let \(X_o\) be the 64 old rows without the intercept, \(H_S=S^\top X_o^\top X_o S/64\) and \(h=t/s\). For any \(\lambda\ge0\) and \(\mu\in\mathbb R\) such that \(B=\lambda H_S+\mu I\succ0\), we have
\[
 \sup_{\|x\|=1,\,x^\top H_Sx\le h^2} F(x)
 \le F(z)-a^\top z+\lambda h^2+\mu+\tfrac14 a^\top B^{-1}a . \tag{A.1}
\]
Indeed \(a^\top x\le x^\top Bx+a^\top B^{-1}a/4\) by completing the square. The supporting plane then gives (A.1). The sphere need not be convex. If \(\mu\ge0\), the bound applies to the ball as well. All 800 positive-tolerance checks gave \(\mu>0.000735\). The exact-retention bound also holds on the ball. Hence these feasible sphere points give the same numerical separations when distance is a cap.

\textbf{Computation and limits.} We used sequential least squares programming initialized by the linearized problem. Let \(c=\lambda_{\min}(H_S)\). For the sphere, \(h^2<c\) is infeasible and \(h^2=c\) restricts \(x\) to the minimum eigenspace. There one uses the projected linear functional directly. For \(a=0\) the tangent is constant. Otherwise, if \(a/\|a\|\) is feasible, take \(\lambda=0\), \(\mu=\|a\|/2\).

For the remaining case \(h^2>c\), put \(y=(I+b(H_S-cI))^{-1}a\) for \(b\ge0\). Bisect only after bracketing \(y^\top H_Sy/\|y\|^2=h^2\). A nonzero component in the minimum eigenspace suffices since the quotient then tends to \(c\). Set \(\lambda=b\|y\|/2\), \(\mu=(1-bc)\|y\|/2\). With \(H_S=\operatorname{diag}(0,1)\), \(a=(0,1)^\top\) and \(h^2=1/4\), the quotient stays at one. If no bracket is found, one may use any valid multipliers for a weaker bound or leave the comparison undecided. The bound needs only the multiplier signs and definiteness, independently of search convergence. The reported checks used physical weights, QR for the nullspace and Cholesky for the quadratic bound.

\begin{table}[!htbp]\centering\small
\caption{Fixed-distance checks. Each panel includes alternate, tied, opposite-sign tying, a rotated basis for tying and the unrestricted 24-weight readout. Failed flags count solver calls without a success flag. All returned points were retained. The gaps are upper bound minus achieved gain in nats.}
\label{tab:matchedchecks}
\begin{tabular}{@{}lrrrl@{}}\toprule
Old-logit requirement & Points & Failed flags & Largest gap & Feasibility error\\\midrule
First eight fixed &200&15&\(1.07\times10^{-15}\)& \(1.53\times10^{-16}\) absolute\\
Four per class fixed &200&7&\(4.87\times10^{-15}\)& \(1.74\times10^{-16}\) absolute\\
64 within tolerance &800&2&\(3.60\times10^{-12}\)& \(3.6\times10^{-14}\) relative excess\\\bottomrule
\end{tabular}
\end{table}

The minimum absolute optimal-gain difference between alternate and tied weights was \(1.15\times10^{-5}\) nat with the first eight anchors and \(1.69\times10^{-4}\) with balanced anchors. The reversal of the initial slope ranking used seed 24104. In the first panel unrestricted updates retain 16 directions and beat each of the three restricted supports in all 40 cases. Their mean held-out old-logit RMS change is 0.10955, compared with 0.06632 for alternate and 0.07048 for tied updates. This comparison changes dimension. No interval arithmetic or inference over randomly sampled tasks is implied.

\subsection{Local prediction across budgets}

\begin{figure}[H]
\centering
\includegraphics[width=\linewidth]{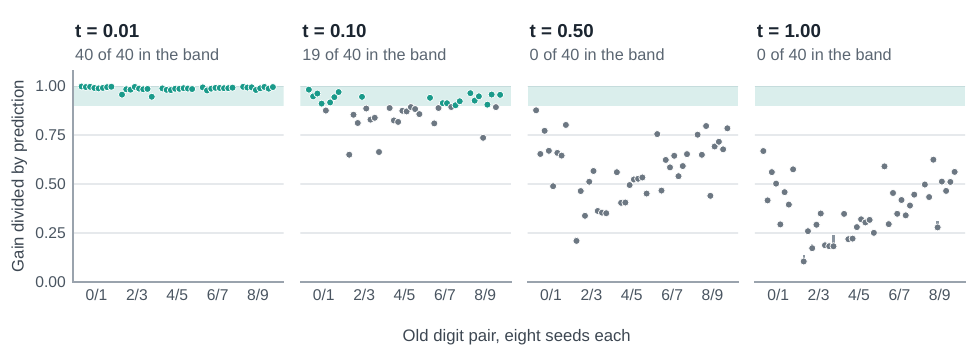}
\caption{Where the prediction fails. Each dot is one projected gain divided by its prediction. Vertical strokes extend to the upper bound in (\ref{eq:optimum}) and can be shorter than the dot. The shaded band marks 10\% agreement. Within each budget the same five transitions appear in order, with eight seeds per transition. At the two largest budgets even the upper endpoints lie below the band.}
\label{fig:digits}
\end{figure}

\subsection{Single replacements, anchor selection and displacement}\label{app:replace}
\textbf{How the main experiment was constructed.} The starting set contains the first four stored anchors from each class. We enumerate removed positions in class order and eligible insertions in stored order within class. Each replacement starts from the original set. Figure~\ref{fig:zero} uses seed 24101, transition \(0/1\) to \(2/3\), and the second replacement, from image index 1025 to 1105 (zero based). We display the first reversal in this example, selected after computing the comparisons. Both supports were defined before evaluating these substitutions. The experiment is retrospective.

For Section~3.3, we form a basis for the nullspace of the seven shared rows restricted to each implementation. Projecting the two alternative rows into that space gives the removed directions in (2). We compare the resulting projectors and slopes with a direct nullspace calculation on each set of eight rows and the stored slopes. The example was chosen after inspecting the results.

For each of the 40 starting sets and 8,960 replacements we computed a nullspace basis by singular value decomposition. For each common seven-image subset we also obtained the eight-image projectors by the rank-one update in Section 3.3. The maximum absolute matrix-entry difference was below \(1.2\times10^{-14}\). For all 8,960 replacements the two projector differences were off the same nonnegative ray. In particular the smallest value of
\[
 \min_{c\ge0}\frac{\|D_T-cD_S\|_F}{\|D_T\|_F}
\]
was 0.09976 to five decimal places, with \(S\) the starting set. Thus the geometric condition for \emph{some} linear task held throughout. The observed loss reversed its ranking in only a subset. This calculation distinguishes an existence statement about possible tasks from a prediction about one given task.

\textbf{Checking 18,000 optima at \(s=0.2\).} A second implementation constructs the protected bases by complete QR. In basis coordinates \(z\) of norm \(s\), it solves \(\nabla f(z)+\lambda z=0,\ \|z\|^2=s^2\) for the logistic loss \(f\) by seven Newton steps from the normalized negative gradient. After renormalization it checks feasibility and forms the supporting-plane upper bound in (4b) at each returned point. The bound is valid regardless of convergence. Maximum anchor error was below \(2.6\times10^{-16}\), maximum absolute bound gap below \(5\times10^{-17}\) nat, taking the absolute residual in each space before the maximum, and the smallest absolute between-support difference exceeded \(3.8\times10^{-7}\) nat. We compare unrounded endpoints with a \(10^{-8}\) nat decision margin. The bounds cover the ball as well as the sphere. All numerical checks use floating-point arithmetic.

At \(s=0.2\), for the analytic test, the projected-step test and the additional-gradient test respectively, the starting set is resolved in 37, 38 and 40 settings. Of the replacements alone 525, 294 and three are unresolved. Combining the two sides gives Table~\ref{tab:stages}. Once computed, the starting comparison is shared by all its neighbors. The initial new gradient is common to both representations and all sets in the same setting. Forming protected projectors and applying the new design matrix still cost work. The decision counts do not by themselves imply a speedup.

\textbf{Displacement sweep and numerical checks.} For each of the 9,000 sets we independently reconstructed both bases using the four bottom eigenvectors of the restricted Gram matrix. Starting from the projected step we iterated normalized negative gradients in the four coordinates. When necessary we damped the update. After ten iterations the new vector was \(s(0.6 H z-\nabla f(z))/\|0.6 H z-\nabla f(z)\|\), with \(H=\|XB\|_2^2/(4m)\) for orthonormal protected basis \(B\). We checked feasibility and (4b) at the returned point irrespective of convergence. At 0.2 the largest difference from the QR gains was below \(6.75\times10^{-14}\) nat. Over \(0.2,0.4,0.6,0.8,1.0\), maximum absolute bound gap and anchor drift were below \(2.1\times10^{-15}\) nat and \(8.6\times10^{-14}\), respectively. The smallest absolute between-space gap exceeded \(2.5\times10^{-8}\) nat.

\textbf{Choosing the examples.} Figure~\ref{fig:spaces}A uses seed 24102, \(0/1\) to \(2/3\), substitution 111 (202 to 1039). Among changes in reversal status resolved at both ends by the added gradient, with a constant starting winner, we maximized the smallest of the four winning margins. In units of nats the original and replacement gaps are \(+0.003120,+0.002671\) at 0.2 and \(+0.007114,-0.003835\) at 1.0. Panel B uses seed 24108, \(6/7\) to \(8/9\), substitution 221 (707 to 337). Its replacement gaps at 0.2, 0.8 and 1.0 are \(+0.00018263,-0.00001834,+0.00009308\). Of the 41 pairs that change status in the interior despite agreeing at both ends, the remaining 40 switch individual winners between endpoints. Counts by setting among these 41 are 30, 10 and 1. We selected both panels after examining the results.

\textbf{Point and interval tests.} The quadratic score is \(sk_i-\tfrac12s^2v_i^\top\nabla^2 L(\theta)v_i\). The midpoint averages the projected gain and its refined upper bound. A wrong decision means the predicted change of winner differs from the optimum-based comparison. For the three separation rules in Table~\ref{tab:stages}, certified reversal counts at 0.2 are 1,820, 1,984 and 2,334. At 1.0 they are 634, 1,231 and 2,174. The directional slope alone predicts 2,334 reversals at either distance, including 23 false positives at 0.2. The largest missed gain when choosing directly by observed projected gain is 0.0000461 nat or less at 0.2 and 0.00805 or less at 1.0.

The interval calculation uses the projected direction at the initial model, and three supporting planes per space at \(0,a,b\). We checked the minimum in (4c) by evaluating line intersections and independently intersecting the three intervals where the chord fails to beat each line by more than \(10^{-8}\) nat. The methods agreed. The point tests use only data from their own radius and the origin. The interval test may reuse both endpoints. It fixes the winner for 8,091 of 9,000 individual sets. If the whole-interval test fails, we retain agreement of strict certificates on both halves, resolving 8,578 sets in total. The paired counts require decisions on both sets. All interval decisions agree with all five solved radii. These spot checks alone cannot establish interval coverage.

\textbf{Sensitivity and transfer at fixed cost.} At 0.2 the 40 neighborhoods give 1 to 153 reversals per 224, median 56. Requiring both winning margins above 0.001 nat leaves 1,614 reversals in 34 settings. At 0.01, 153 remain in 12. At 1.0 the corresponding counts are 2,182 in 40 and 1,250 in 31. Requiring the minimum chord advantage over the competing upper envelope to exceed 0.001 nat on both sides certifies 1,426 persistent reversals in 33 settings. Raising this threshold to 0.01 certifies exactly the same 153 pairs found at 0.2, across 12 settings. These are descriptive thresholds chosen after inspecting the data. Switching to the training winner after replacement instead of keeping the original choice, with both supports optimized under the new set, gains 0.001645 nat on average at 0.2 across all replacements. Mean new-test gain from switching is 0.001756 nat, before any selection cost.

We drew four anchors uniformly without replacement per class anew in each of 128 trials per setting (seed 521027), then chose one position and one unused image of that class uniformly. We observed 1,172 reversals in 5,120 trials at distance 0.2. Counts range from 16 to 42 reversals per 128. In a separate control, 1,024 standard Gaussian gradients per setting (seed 520271) each define one linear loss applied to both spaces and all 225 sets. The resulting mean reversal frequency of 20.08\% measures geometric sensitivity under that distribution. It supplies no significance test for task specificity. Neither sampling design gives independent tasks.

Of the original 2,337 reversals at 0.2, 1,493 retain both winners by mean new test cross-entropy. In 1,158 the training winner after replacement moves old test logits more in RMS. With all 64 anchors and positive drift, 102 of 160 comparisons reach the limit on both sides to relative tolerance \(10^{-7}\). Alternate wins 43 of these and tied wins 59.

\textbf{Other protection sets.} The first eight stored anchors are from one class. The balanced starting set shares four of these. At \(s=0.2\), moving from no protection to the first eight or to the balanced eight changes the winner in 15 and 16 of 40 settings, respectively. Without protection both spaces have dimension twelve, and alternate weights win 23 settings. With the first eight and balanced eight they win 18 and 15. Moving between the two eight-image sets reverses 19 rankings. The one-step test certifies 17 of these reversals on both sides and 13 retain both rankings by mean new test cross-entropy. In the first-eight comparison the training winner has the larger held-out old RMS change in 30 settings. Across the two panels an orthogonal change of coordinates within the tied space changes the computed gain by less than \(7\times10^{-16}\) nat.

\begin{figure}[!htbp]\centering
\includegraphics[width=\linewidth]{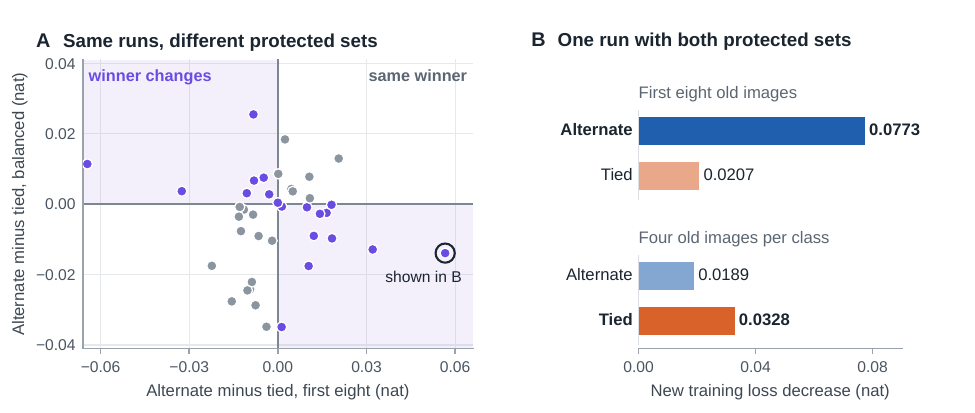}
\caption{A separate change of four anchors. \textbf{A}~Shading marks reversals in the optimal new training gain. \textbf{B}~The run with the largest minimum one-step separation margin among the reversing pairs (seed 24101). Each space retains four directions and all four steps have length 0.2. This comparison changes the class balance, unlike the single replacement in Figure~\ref{fig:zero}.}
\label{fig:contrast}
\end{figure}

As a sensitivity check, for each setting we sampled 256 balanced sets with four anchors per class drawn without replacement within each class (NumPy generator seed 426017). All 40 settings contained one-step certificates in both directions. Across 10,240 draws alternate weights won 4,226, tying won 5,695 and 319 comparisons remained undecided. This check reuses the same finite pools and only tests individual sets. It does not count single replacements.

\begin{table}[!htbp]\centering\small
\caption{Sensitivity of the decision test to distance. Each entry counts resolved comparisons out of 40 for one fixed anchor rule. Each column adds information to the preceding test in its panel.}
\label{tab:radii}
\begin{tabular}{@{}rrrrrrr@{}}\toprule
&\multicolumn{3}{c}{First eight}&\multicolumn{3}{c}{Four per class}\\
\cmidrule(lr){2-4}\cmidrule(l){5-7}
Distance & Analytic & One step & Extra gradient & Analytic & One step & Extra gradient\\\midrule
0.02 &39&39&40&40&40&40\\
0.10 &38&38&40&38&40&40\\
0.20 &38&38&40&37&38&40\\
0.50 &32&36&40&32&36&40\\
1.00 &24&32&40&26&32&40\\
2.00 &12&21&37&15&25&36\\
4.00 &3&11&26&2&14&24\\\bottomrule
\end{tabular}
\end{table}

At \(s=0.2\) with the first eight, the two projected slopes give the correct order 39 times. On one \(8/9\) to \(0/1\) split they favor tying by 0.000434 nat after multiplication by distance, yet the finite optimum favors alternate weights by 0.000132. The one-step bounds overlap and the test abstains. One more gradient resolves the case. At distance 4 even that refinement leaves many comparisons unresolved.

\subsection{Persistent rankings and held-out outcomes}\label{app:heldout}
\textbf{Three-line calculation.} For the three-line row of Table~\ref{tab:interval}, we recomputed the minimum of \(C_A-\min_r U_{Br}\) independently. Write \(h_r=C_A-U_{Br}\). Choosing \(s\) is equivalent to mixing the two endpoints. The finite minimax theorem gives
\[
 \min_{s\in[a,b]}\max_r h_r(s)
 =\max_{\lambda\in\Delta_3}\min_{t\in\{a,b\}}\sum_r\lambda_r h_r(t).
\]
Here \(\Delta_3\) is the simplex of weights on the three lines. The optimal point in the planar convex hull of endpoint pairs can be taken on its boundary, hence on a segment between two vertices. Checking vertices and intersections of those segments with the diagonal gives the same margins to within \(1.3\times10^{-14}\) nat. Among the 155 comparisons gained over the line at 0.2, the smaller certified margin across the two sets has median 0.000387 nat and maximum 0.002282 nat. The 60 extra reversals span 25 settings.

In the original five-radius check we reconstructed protected bases by singular value decomposition and used constrained Newton steps followed by normalization on the sphere. We checked the upper bound at every returned solution. Across 90,000 training optima the maximum absolute bound gap was below \(1.2\times10^{-16}\) nat and the greatest discrepancy between recomputed and stored differences in gain was below \(1.9\times10^{-13}\) nat. The winner for each set at each distance was then evaluated on the unused new and old images.

\textbf{Adaptive interval check.} This check regenerates the features and splits from the stored pixels and seeds, uses the original old fits, and rebuilds all protected bases by complete QR. All 18,000 restricted designs have rank eight (minimum singular value 0.0131). In each four-dimensional space we take tangent Newton steps and renormalize to the specified radius. At each of the five grid distances we compare feasible gains and supporting upper bounds in both directions.

For margin \(c\), retain a proposed winner on a set only if its lower gain minus the rival upper gain exceeds \(c+10^{-12}\) nat at every grid point. To exclude an orientation require its upper gain minus rival lower gain below \(c-10^{-12}\) at some grid point. There were no ambiguous tests. For \(c=10^{-8}\) this leaves 8,770 of 9,000 sets. Pairing each start with its own 224 neighbors leaves 8,339 fixed pairs, including 2,011 with opposite winners. In the enumeration of Appendix~\ref{app:replace}, the endpoint orientation changes occur at seed 24106, swaps 9 and 220, and the interior loss of the reversal at seed 24108, swap 221. All three use \(67\to89\).

For each retained set start with \([l,r]=[0.2,1]\). At \(m=(l+r)/2\), solve both sphere problems. Write \(d\) for the proposed winner's step, \(e\) for its rival's and \(g_e=\nabla L(\theta+e)\). With \(P_R\) the rival projector compute
\[
 b(u)=G(ud/m)-G(e)-g_e^\top e-u\|P_Rg_e\|,\qquad u\in\{l,r\}.
\]
The rescaled winner is feasible by linearity. The line through these endpoint differences is a lower bound on the optimal gain gap by concavity and the rival supporting plane. If both values exceed \(c+10^{-12}\), accept the interval. Otherwise split at \(m\) and repeat, allowing different directions on different subintervals while retaining the winner. A failure at depth 16 would leave that set undecided. Optimal trial steps are useful for tightness, though the inequality needs only feasibility and a valid supporting plane.

\textbf{Coverage and cost.} Every retained set passed. For \(c=10^{-8}\), 11,306 interval tests produced 10,038 accepted segments at depth at most seven. Their smallest endpoint bound was \(3.26\times10^{-8}\) nat. At \(c=0.001,0.01\), respectively, 8,264 and 4,074 sets passed, requiring 11,324 and 5,446 tests. Each test uses two midpoint solves and two rescaled loss evaluations. Together with the shared 90,000 grid solves this gives 146,152 sphere solves. The maximum absolute support residual on the grid was below \(2\times10^{-16}\) nat. The accepted segments cover \([0.2,1]\) for every retained set. The buffer is a numerical precaution. We use double precision without rigorous rounding-error enclosures.

\begin{table}[!htbp]\centering\small
\caption{Persistent training reversals by required margin (nat). New test rows require both sets at all five radii. Old test rows compare the winner with its rival after replacement at all five radii. The two methods use the same pairs.}\label{tab:unseen}
\begin{tabular}{@{}lrrrrrr@{}}\toprule
&\multicolumn{3}{c}{Three lines}&\multicolumn{3}{c}{Adaptive check}\\
\cmidrule(lr){2-4}\cmidrule(l){5-7}
Minimum margin & \(10^{-8}\) & 0.001 & 0.01 & \(10^{-8}\) & 0.001 & 0.01\\\midrule
Persistent reversals &1,676&1,426&153&2,011&1,591&153\\
Same new test winners &1,191&1,079&153&1,361&1,204&153\\
New test margins above threshold &1,191&905&110&1,361&994&110\\
Higher old test RMS drift &871&754&126&1,034&835&126\\
Higher old test loss &904&744&99&1,089&817&99\\\bottomrule
\end{tabular}
\end{table}

\begin{table}[!htbp]\centering\small
\caption{Reversals by digit transition. Each row covers eight starts with 224 swaps each. The last three columns require persistence over the full interval. The last column uses either method.}\label{tab:bytransition}
\begin{tabular}{@{}lrrrr@{}}\toprule
Transition & At 0.2 & Three lines & Adaptive & Above 0.01\\\midrule
\(01\to23\)&270&222&260&30\\
\(23\to45\)&456&364&438&29\\
\(45\to67\)&427&338&409&61\\
\(67\to89\)&709&454&527&0\\
\(89\to01\)&475&298&377&33\\\midrule
All&2,337&1,676&2,011&153\\\bottomrule
\end{tabular}
\end{table}

Persistent reversals range from zero to 114 per start (median 48). The transition with the most point reversals contributes none above 0.01 throughout. Each substitution carries equal weight. The shared starts, features and images preclude an independent-trials interpretation.

\textbf{Accuracy and absolute old loss.} Classify a nonnegative logit as odd. For the 153 pairs above 0.01 nat, the training winner has at least the rival's new test accuracy on all ten comparisons in 20 cases and strictly higher accuracy in six. After replacement at 0.2 the counts are 82 better, 51 tied and 20 worse. Across the five post-replacement radii, old loss exceeds the initial value every time in 87 cases, decreases every time in 33, and has mixed outcomes in 33. Old accuracy falls below its initial value at least once in 39 cases and at all five radii in none. These are retrospective comparisons at measured radii.

The exploratory resample in Section~5.3 uses generator seed 628317. For each of the 40 settings, draw 128 balanced starts of four images per class, with one spare per class drawn without replacement within each draw. Replace one uniformly chosen position by its same-class spare. We resolved 4,307 of 5,120 comparisons across the interval. Of the 758 certified reversals, 600 retained both winners at every test distance. This resample differs from the pointwise check in Appendix~\ref{app:replace}. We do not pool the samples.

\subsection{Additional sensitivity checks}\label{app:sensitivity}
These checks reuse archived digit pixels and indices. Generator seed \(732204+10\,\mathrm{seed}+\mathrm{transition}\) selects 60 balanced starts and same-class replacements per setting. Random update bases use a separate generator with leading constant 832204. Wider old classifiers use the original 220 fitting images and ridge coefficient 0.005. The original 24-feature generator is consumed before reconstructing the class permutations, keeping the indices fixed across widths. Feature weights use the same seed with the new matrix shape.

Each comparison uses an SVD protected basis and equality-constrained Newton steps on the sphere. A supporting-plane bound is evaluated independently of the stopping condition. Over the six rows the largest bound gap is below \(10^{-12}\) nat. The run took about 18 seconds of wall time with one thread requested.

The original 2,337 reversals have paired margin median 0.0025693 nat. Its relative counterpart is 9.4263\%. Each pair takes the smaller gap across original and replacement sets; each relative gap first divides by the larger optimum in its set. The thresholds and robustness configurations are retrospective. Figure~\ref{fig:zero} is a selected example; its guaranteed replacement-side interval margin 0.0098035 nat is below 0.01.

These readouts use random features. We have not compared against relaxed OGD or A-GEM variants under matched constraints.

\section{Multilayer adaptation and held-out transfer}\label{app:language}
\subsection{Data, training and evaluation}\label{app:data}
We take the \href{https://ndownloader.figshare.com/files/5975967}{20 Newsgroups by-date archive} and retain four topics, \texttt{rec.sport.hockey}, \texttt{comp.windows.x} (X Window System, abbreviated X11), \texttt{sci.space} and \texttt{talk.politics.guns}. We remove headers, obvious quoted lines and signatures, require at least 450 characters and select articles in a deterministic shuffled order within each topic and split. We exclude repeated normalized subjects or opening strings across the selected set. Related threads and pretraining exposure remain possible. The first 65 tokens of each article give 64 next-token targets. Each domain contributes 96 training articles and 48 original test articles. Appendix~\ref{app:paths} adds a separate test sample. The training and evaluation caches are separate. Only the first 24 training articles from each relevant domain enter the local comparison, which shares examples with the training run used to construct its axes.

The base model has 8,190,735,360 parameters. We cache the inputs to block 33 of 36 in bfloat16. A check in bfloat16 matches the complete model on all 64 target losses in the first eight-article test batch. Subsequent training and evaluation recompute blocks 33--36 and the language head in float32 for all checkpoints, including the unadapted reference. Each MLP down projection receives a trainable product \(BA\), where \(A\) has eight rows initialized with independent centered Gaussian entries of variance \(1/12288\), and \(B\) has eight columns initialized at zero. Both factors train. Earlier adapters can change the inputs of subsequent blocks. No prompt or classification head is used.

For each seed 25101--25103, we train on the old domain and then on the new one with 48 Adam updates per stage, four shuffled passes, batches of eight, learning rate \(3\times10^{-4}\), and gradient norm clipping at one. Optimizer moments restart at the transition. The primary objective averages the last eight target losses per article. The other positions provide a sensitivity check on the same articles. All six training runs share the domain-specific splits. The test articles enter neither the updates nor the choice of candidates.

\begin{table}[!htbp]\centering
\caption{Test NLL changes, averaged over three seeds. Old acquisition is the reduction from the base model to the old checkpoint. Forgetting is the subsequent increase on the old domain. New gain is the subsequent decrease on the new domain. The last eight positions are the primary window.}
\label{tab:windows}\small
\begin{tabular}{@{}llrrr@{}}
\toprule
Transition & Positions & Old acquisition & Forgetting & New gain\\
\midrule
Hockey $\to$ X11 & Last 8 & +0.12493 & +0.08537 & +0.05005\\
 & First 56 & +0.13165 & +0.05172 & +0.01446\\
 & All 64 & +0.13081 & +0.05593 & +0.01891\\
\midrule
Space $\to$ Gun politics & Last 8 & +0.09026 & +0.03344 & $-0.03899$\\
 & First 56 & +0.09302 & +0.05122 & $-0.02423$\\
 & All 64 & +0.09268 & +0.04899 & $-0.02607$\\
\bottomrule
\end{tabular}
\end{table}

For descriptive 95\% intervals we average the paired loss changes over seeds per article, resample 48 articles with replacement within each domain 20,000 times and take percentile limits. On hockey to X11, the primary intervals are \([0.042,0.128]\) for forgetting and \([-0.007,0.110]\) for new gain. After averaging the three seeds per article, 27 of the 48 new articles show a positive primary gain. Over all 64 positions of the same articles these become \([0.040,0.073]\) and \([0.0003,0.0374]\). The estimates condition on the fitted models and domains. They do not quantify variation over tasks, and related articles could reduce effective sample size.

\subsection{Within the direct path family at a common drift limit}\label{app:family}
Here we allow the weight displacement to vary. In the direct family of Section~\ref{sec:paths}, each coordinate \(u_j\) multiplies the learned matrix change in one layer (Appendix~\ref{app:paths}). Let \(q\) collect the log probabilities of the 192 observed old targets and \(f\) be mean new fitting NLL. With \(H=Dq(0)^\top Dq(0)/192\) and \(g=\nabla f(0)\), we compare uniform scaling (\(\mathbf 1_4\)), the coordinate gradient (\(-g\)) and the metric direction (\(-H^{-1}g\)).

We use the RMS change in the log probabilities of the observed target tokens, with the input text fixed. This controls neither all logits nor a divergence between the entire token distributions. Central differences at steps 0.01 and 0.005 estimate \(Dq\) and \(g\). Using negative log probabilities instead of log probabilities to compute the Gram matrix has no effect on it. At step 0.005, the smallest singular values of \(Dq/\sqrt{192}\) range from 0.0154 to 0.0295 and condition numbers from 6.85 to 19.01. Halving the difference step changes \(\kappa=\sqrt{g^\top H^{-1}g}\) by at most 0.50\%. These are numerical rank checks on four columns. The complete adapter has more parameters than anchor outputs.

For each direction \(d\), the initial candidate is \(u=td/\sqrt{d^\top H d}\). We measure its RMS drift \(r\). If \(r>t\), we multiply \(u\) by \(\min(0.98,0.985t/r)\) and reevaluate. Nine unsuccessful trials would return the old state. All 54 returned candidates are feasible without that fallback. Realized drift and search cost may differ. The six training runs cost 576 optimizer steps. The subsequent probes cost 183 paired forward evaluations, each on 24 old and 24 new training articles, including the two checkpoints, two derivative estimates and feasibility trials. This accounting excludes prefix caching and test scoring. Neither the unrestricted training cost nor the use of new-domain information to construct the axes can be omitted when assessing a prospective algorithm.

\begin{table}[!htbp]\centering\small
\caption{Medians over the six paths. \(D\) is the achieved fitting gain, \(P=t\kappa\) is the initial local prediction and \(r/t\) is the share of RMS allowance used. The last two columns report changes on held-out articles relative to the old checkpoint. Ratios are taken before aggregation.}
\label{tab:directions}
\begin{tabular}{@{}rlrrrrr@{}}
\toprule
\(t\)&Direction&\(r/t\)&\(D/P\)&Fit gain&Old increase&New gain\\
\midrule
0.01 & Uniform & 0.999 & 0.754 & $+0.01450$ & $-0.00096$ & $+0.00316$\\
 & Gradient & 0.999 & 0.691 & $+0.01321$ & $-0.00091$ & $+0.00291$\\
 & Metric & 0.991 & 0.992 & $+0.01950$ & $-0.00075$ & $+0.00328$\\
\midrule
0.05 & Uniform & 0.994 & 0.736 & $+0.07074$ & $-0.00352$ & $+0.01439$\\
 & Gradient & 0.995 & 0.674 & $+0.06439$ & $-0.00329$ & $+0.01316$\\
 & Metric & 0.977 & 0.925 & $+0.08880$ & $-0.00254$ & $+0.01480$\\
\midrule
0.20 & Uniform & 0.984 & 0.654 & $+0.25261$ & $+0.00515$ & $+0.03494$\\
 & Gradient & 0.984 & 0.603 & $+0.22933$ & $+0.00584$ & $+0.03071$\\
 & Metric & 0.945 & 0.742 & $+0.28098$ & $+0.00626$ & $+0.03541$\\
\bottomrule
\end{tabular}
\end{table}

At \(t=0.20\) on hockey to X11, the metric step relative to uniform scaling changes old test NLL by \(-0.00277\) and new test NLL by \(+0.01190\). Paired article intervals are \([-0.01467,0.00902]\) and \([-0.00016,0.02463]\), respectively. The contrast with unrestricted adaptation is appreciably larger on the old domain, \(-0.07071\) with interval \([-0.09649,-0.04488]\). The intervals are descriptive and unadjusted for multiple comparisons.

\subsection{Accounting for a step's shortfall}
The fitted metric direction leads the other two directions in all 18 comparisons on the fitting subset. Its median paired gain advantage relative to uniform scaling is 32.3\%, 25.7\% and 8.8\% in increasing budget order. The small-step fit ordering is expected from construction. Persistence at finite steps and transfer beyond that subset are separate questions.

Let \(s=\sqrt{u^\top H u}\) denote linearized drift and \(D=f(0)-f(u)\). For the estimated local model the following identity holds at any returned step.
\[
 1-\frac{D}{P}
 =\underbrace{1-\frac{r}{t}}_{\text{unused budget}}
 +\underbrace{\frac{r-s}{t}}_{\text{drift discrepancy}}
 +\underbrace{\frac{s+g^\top u/\kappa}{t}}_{\text{directional loss}}
 +\underbrace{\frac{-g^\top u-D}{P}}_{\text{loss discrepancy}} .
\]
Cauchy--Schwarz makes the third term nonnegative. It vanishes on the positive ray through \(-H^{-1}g\). Both discrepancies are signed and include numerical derivative error. At \(t=0.20\) the mean gap on this ray is 0.3171. In order, the four mean terms are \(0.0687,-0.0319,0,0.2804\) up to rounding. Most of the shortfall therefore comes from a smaller decrease than the new loss slope predicts at the returned displacement. This is an accounting identity for achieved progress. A different feasible step might do better.

\begin{figure}[!htbp]\centering
\includegraphics[width=\linewidth]{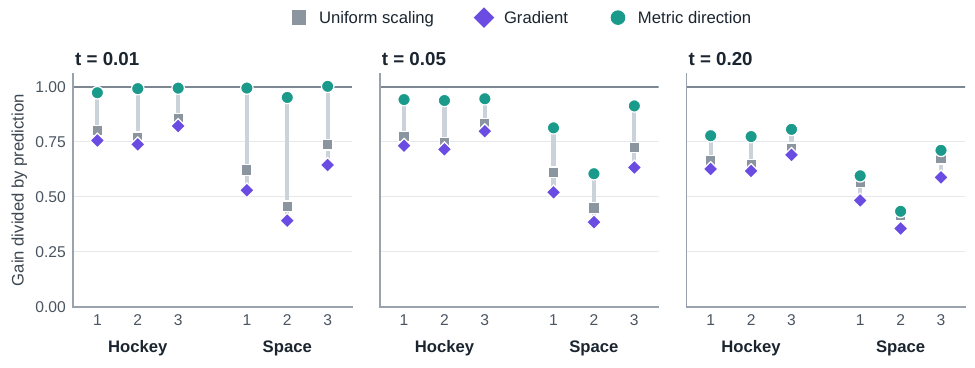}
\caption{Fitting gain divided by the local prediction for the three directions. Each budget uses the same six training runs, numbered by seed within each old domain. A ratio below one does not by itself establish an error in the predicted optimum.}
\label{fig:ratios}
\end{figure}

\textbf{Role of signed layer changes.} All six metric rays reverse at least one layer coefficient. At \(t=0.20\), all six exceed one in at least one coordinate, with maximum 9.97. Small anchor drift can thus coexist with considerable extrapolation. In a retrospective check we maximize \(-g^\top v\) subject to \(v^\top H v\le1\) and \(v\ge0\), enumerating the 15 nonempty supports. For the best candidate \(v\), let \(c=-g^\top v>0\). We check \(v^\top Hv=1\), \(\eta=g+cHv\ge0\) and \(\eta_i v_i=0\) to numerical tolerance. For any feasible \(w\),
\(-g^\top w=cv^\top Hw-\eta^\top w\le c\).
The loss \(1-c/\kappa\) from prohibiting reversals has median 2.16\% and ranges from 0.096\% to 15.30\%. Redistributing the budget thus retains much of the local gain in these runs. The check concerns only the linearized problem.

\begin{figure}[!htbp]
\centering
\includegraphics[width=\linewidth]{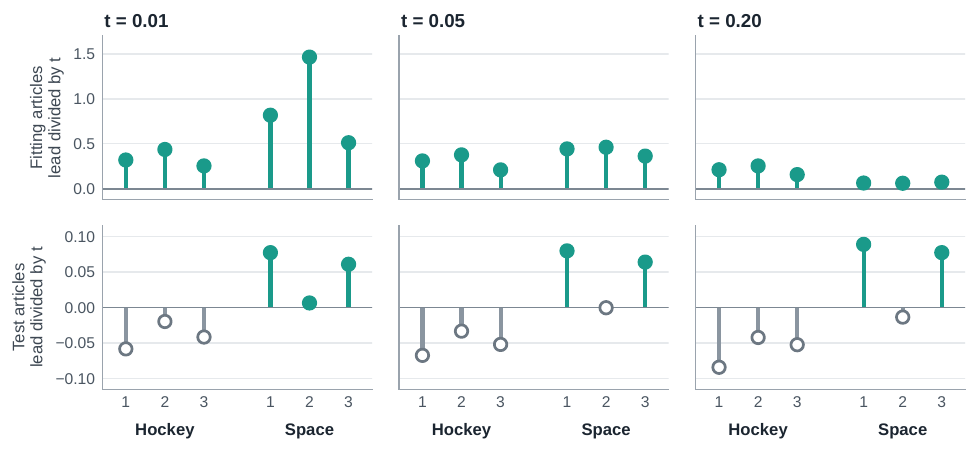}
\caption{Does the metric direction lead? Each point is its gain minus the larger gain of the two alternatives, divided by the common RMS allowance \(t\). Above zero (filled) favors the metric step. The rows use different scales. Numbers identify seeds within each old domain. The fitting advantage survives on a subset of the space transitions and on none of the hockey transitions.}
\label{fig:rankchange}
\end{figure}

\textbf{Transfer without matching displacement.} Figure~\ref{fig:rankchange} compares the metric step with the better alternative on each sample. The metric direction leads on the original new test articles in zero of nine hockey-to-X11 comparisons and seven of nine gun-politics comparisons. All 18 metric and 18 uniform steps improve new test NLL over the old checkpoint. Eleven metric steps exceed the RMS allowance on the original old test articles. On hockey to X11 the mean changes at \(t=0.20\) appear below.

\begin{table}[!htbp]\centering\small
\caption{Hockey to X11 at \(t=0.20\) without matching weight movement. Changes are measured from the old checkpoint. Unrestricted adaptation has no drift limit.}
\label{tab:language}
\begin{tabular}{@{}lrr@{}}\toprule
Update & Old increase & New gain\\\midrule
Unrestricted adaptation & 0.08537 & 0.05005\\
Uniform scaling & 0.01743 & 0.06195\\
Coordinate gradient & 0.01783 & 0.06013\\
Metric direction & 0.01466 & 0.05004\\\bottomrule
\end{tabular}
\end{table}

The paired article interval for the new NLL difference between metric and unrestricted steps is \([-0.0314,0.0322]\). Limiting the update reduces average forgetting here. The ordering of the feasible directions on test articles remains uncertain.

\subsection{Equal-distance comparison across four paths}\label{app:paths}
\textbf{Separate test sample.} The original test results were known when this comparison was designed. From the same by-date test archive we drew another 24 articles per domain in deterministic shuffled order (seeds 86431--86434 in the order of Appendix~\ref{app:data}). We excluded normalized subjects and 100-character normalized opening strings already used, and overlap exceeding 40\% of the smaller set of word trigrams formed from the first 100 words. We compared to all previously used articles and earlier selections. This reduces overlap without ensuring independent threads or novel pretraining content. All 96 articles were selected before searching the four paths. Neither test cohort entered candidate selection.

\textbf{Paths and distance.} In each layer let \(O=BA\) and \(N=DC\) be the old and new adapter matrices, \(\Delta=N-O\), and \(P_A=A^\top(AA^\top)^{-1}A\) the projector onto the row space of the full-row-rank \(A\). Write \(\Pi_8\) for a best Frobenius approximation of rank at most eight, obtained by retaining the leading eight singular components. For one layer coefficient \(v\), the four adapter matrices are
\[
\begin{aligned}
 M_{\rm direct}(v)&=O+v\Delta,&M_{\rm factor}(v)&=[B+v(D-B)][A+v(C-A)],\\
 M_{\rm row}(v)&=O+v\Delta P_A,&M_{\rm trunc}(v)&=\Pi_8(O+v\Delta).
\end{aligned}
\]
The direct path has rank at most 16 and the other three have rank at most eight in exact arithmetic. All start at \(O\). At \(v=1\) the fixed-row path generally misses \(N\). The coefficients \(u_j\) can fall outside \([0,1]\). For a given family, distance is \(\big(\sum_{j=1}^4\|M_j(u_j)-O_j\|_F^2\big)^{1/2}\), where \(j\) indexes layers. Uniform scaling sets all four direct coefficients equal. Its feasible step in Appendix~\ref{app:family} sets the reference distance for each run and \(t\).

\textbf{Numerical representation.} Orthonormal bases for the joint columns of \([B,D]\) and \([A^\top,C^\top]\) represent each adapter by a \(16\times16\) core between two isometries, preserving the Frobenius norm and enabling a small singular value decomposition. We evaluate bases and cores in float32 and recompute distances using the stored Gram matrices. The maximum relative distance error over 864 candidates is below \(1.19\times10^{-7}\).

The initial rank check used cores before casting. For the reconstructed float32 cores, an absolute \(10^{-10}\) singular-value cutoff gives numerical ranks above eight in 79 of 144 factor cores and 80 of 144 truncated cores (36 selections per family, four layers each). All have rank at most eight at a cutoff of \(10^{-7}\) times their largest singular value. The Frobenius norm of the discarded tail relative to the full core is below \(1.5\times10^{-8}\), consistent with rounding.

\textbf{The local search problem.} Let \(u\in\mathbb R^4\) contain the layer coefficients and \(D_s\) be diagonal with the Frobenius norms of the four path derivatives at zero. The layers occupy disjoint blocks of weights. Write \(J_o\) for the derivative of the anchor residual divided by \(\sqrt{192}\), \(g\) for the new fitting gradient, and \(d\) for the requested distance. We estimate both derivatives with central differences of size 0.005 per coordinate. In coordinates \(u=dD_s^{-1}x\), the tangent problem is
\[
 \max_{\|x\|=1,\,x^\top H_s x\le(t/d)^2}-d g^\top D_s^{-1}x,\qquad
 H_s=(J_oD_s^{-1})^\top(J_oD_s^{-1}).
\]
The smallest singular value of \(J_oD_s^{-1}\) across the four families and six checkpoints is 0.00806. Thus these estimated four-column maps have no exact first-order kernel. This comparison concerns positive drift. We solve the linear problem by the spectral search in Appendix~\ref{app:matched-digit} and check the upper bound (A.1) for each initial linear optimum. The largest absolute gap over 144 checks is below \(3\times10^{-16}\) nat per token. This is a check on the estimated linear problems only.

For each family we propose the directions corresponding to \(1,0.97,0.90,0.75\) times the limit, the minimum-drift direction with favorable sign and a common positive coefficient. If a tightened local problem is infeasible, we propose the minimum-drift direction instead. Along each ray we set the actual distance analytically for the affine paths and by scalar bisection for the others. Coefficients may be negative. We evaluate all six proposals, including duplicates, and break ties by proposal order. The best feasible training gain determines the endpoint. No shorter fallback is used. A feasible point was found in all 144 conditions. The sixth direct proposal is uniform scaling. It passed in all 36 cases, so selection guarantees at least its fitting gain.

\begin{table}[!htbp]\centering\small
\caption{Strict wins of direct interpolation over each comparator in 18 paired conditions per distance. Fit uses the selection sample. Test and Extra refer to the original and additional new-domain samples. At reference distance one direct and uniform endpoint coincides. Counts do not condition on held-out old drift.}
\label{tab:allpaths}
\begin{tabular}{@{}lrrrrrr@{}}\toprule
&\multicolumn{3}{c}{Reference distance}&\multicolumn{3}{c}{Half distance}\\
\cmidrule(lr){2-4}\cmidrule(l){5-7}
Comparator & Fit & Test & Extra & Fit & Test & Extra\\\midrule
Factor &18&18&18&18&18&18\\
Fixed row space &18&9&9&18&9&9\\
Truncation &16&16&14&18&18&18\\
Uniform &17&3&5&18&4&7\\\bottomrule
\end{tabular}
\end{table}

\textbf{Old target-token drift and signed loss.} At half distance every family selects the first proposal and all five methods meet both held-out drift checks. At reference distance, direct, factor, fixed row, truncation and uniform pass the additional old check in 7, 9, 2, 9 and 7 of 18 conditions, respectively. Direct and factor pass together in seven. In all 18 conditions both steps reduce mean additional old NLL, with direct reductions between 0.00188 and 0.03781 nat per token. A large RMS change can therefore coexist with an improvement in mean loss. On the fitting sample, direct uses no more drift than factor while gaining more in seven of 18 reference comparisons.

\begin{table}[!htbp]\centering\small
\caption{Direct versus uniform at reference distance. Counts compare new NLL reductions. Mean difference is direct gain minus uniform gain in nats per token. Both pass uses the corresponding held-out old sample after selection.}\label{tab:conditional}
\begin{tabular}{@{}llrrrrr@{}}\toprule
Sample & Old check & Pairs & Direct wins & Ties & Uniform wins & Mean difference\\\midrule
Original & All &18&3&1&14&\(-0.0014341\)\\
& Both pass &9&3&1&5&\(-0.0001497\)\\\midrule
Additional & All &18&5&1&12&\(-0.0006717\)\\
& Both pass &7&5&1&1&\(+0.0000282\)\\\bottomrule
\end{tabular}
\end{table}

Both filtered subsets in Table~\ref{tab:conditional} contain only the transition from space to gun politics. Conditioning on held-out drift changes the mix of transitions and yields a descriptive comparison only. These subsets cannot be used to choose a step prospectively.

\textbf{Article uncertainty.} We average paired differences over the three seeds for each article before drawing 30,000 bootstrap samples of articles within a domain. We use the 2.5th and 97.5th percentiles without multiplicity adjustment. The estimates condition on the fitted models and domains. Conditions share articles, runs and nested drift limits. All six additional-sample intervals for direct minus factor gain are positive at half distance, as are four of six at reference distance. The corresponding original-sample counts are six and six. The smallest direct advantage over factor across individual conditions, distances and test samples exceeds 0.000188 nat per token.

\begin{table}[!htbp]\centering\small
\caption{Direct minus uniform new gain on additional articles at reference distance, in thousandths of a nat per token. Each estimate averages all three seeds. Positive values favor direct. Intervals are pointwise.}\label{tab:uniformci}
\begin{tabular}{@{}lrrr@{}}\toprule
Transition & \(t\) & Mean & 95\% article interval\\\midrule
Hockey \(\to\) X11 &0.01&\(-0.2221\)&\([-0.5516,0.1093]\)\\
&0.05&\(-1.1011\)&\([-2.6874,0.5328]\)\\
&0.20&\(-2.7717\)&\([-8.6430,3.1073]\)\\\midrule
Space \(\to\) Gun politics &0.01&\(+0.0044\)&\([-0.0189,0.0286]\)\\
&0.05&\(+0.0193\)&\([-0.0945,0.1378]\)\\
&0.20&\(+0.0407\)&\([-0.2922,0.3958]\)\\\bottomrule
\end{tabular}
\end{table}

All six intervals in Table~\ref{tab:uniformci} include zero, as do all six at half distance. This leaves the ordering uncertain and does not establish equivalence.

\textbf{Sensitivity of close decisions.} Recomputing the 864 fitting scores from archived target losses recovers all 144 selections. The nearest threshold was the first truncation proposal at reference distance for space to gun politics, seed 25103. Its RMS of 0.0100001284 exceeded \(t=0.01\) by \(1.28\times10^{-7}\), so the second proposal was selected. This check reuses recorded outputs and leaves stability under higher-precision inference open. Baseline and uniform comparisons with the earlier evaluation differed by less than \(2.4\times10^{-5}\) nat per individual token. This check supplies no error bound for paired means.

At reference distance the three strict original-sample wins of direct over uniform are each below \(8\times10^{-6}\) nat per token. Treating absolute differences up to \(10^{-5}\) as ties gives direct wins, ties and losses of 0/5/13 on the original sample and 3/5/10 on the additional sample, before filtering. The band illustrates sensitivity to small differences.

\textbf{Cost.} In addition to the 576 historical Adam steps and the earlier probes, the matched comparison uses 1,062 paired fitting evaluations (six origins, 192 derivative evaluations and 864 candidates). We scored 180 selected or control endpoints and six origins, each on 144 articles. A single accelerator allocation including startup, an eight-article check, selection and evaluation took 666 seconds. The timing excludes initial model training and historical cache preparation.

\subsection{When the constraint matters and how the path is specified}
Write \(Z=J_oD_s^{-1}\) and \(b=D_s^{-1}g\). Before any radial correction the unconstrained linearized step on the sphere uses a fraction \(d\|Zb\|/(t\|b\|)\) of the drift allowance. Across 72 cases this ranges from 0.622 to 0.775 at half distance and from 1.245 to 1.550 at reference distance. Thus all unconstrained directions pass at half distance and none at reference distance. At half distance, rounding coefficients to nine decimal places leaves three distinct proposals in 66 cases and four in six. At reference distance all six are distinct and 27 first proposals are selected. Direct minus factor mean gain on the additional articles remains positive after omitting any single article for each domain and allowance at both distances, averaging seeds first.

\textbf{Changing one endpoint's factorization.} The derivative of the factor path at the old endpoint is \(DA+BC-2BA\) in the notation of Appendix~\ref{app:paths}. Replacing only the new factors by \((-D,-C)\) preserves \(DC\) but changes this derivative to \(-DA-BC-2BA\). In the 24 layer instances the acute angles between the two tangent lines in Frobenius geometry range from \(63.05^\circ\) to \(77.66^\circ\), with median \(69.51^\circ\). This alters the path between fixed endpoints. It differs from transporting an entire path by a coordinate change. We measured angles only. The gain comparison in Section~\ref{sec:paths} applies to the original saved factors and finite proposals. It gives no ordering of unrestricted adapter spaces.

\section{Proof of the ranking theorem}\label{app:proof}
\emph{Proof.} Affinity makes the protected subspace exact on the ball. Convexity gives \(G(\delta)\le -g^\top\delta=-(P_{i,S}g)^\top\delta\le sk_{i,S}\) for each feasible step. The stated step is feasible. Taylor's formula with integral remainder gives the directional bound. For a linear loss the upper bound is attained, and \(k_{A,S}^2-k_{B,S}^2=g^\top D_Sg\).

For the existence claim, equal dimensions imply that both differences have trace zero. The nonzero symmetric matrix \(D_S\) is therefore indefinite. Write \(q_U(x)=x^\top D_Ux\). If no such loss exists, then \(q_S(x)>0\) implies \(q_T(x)\ge0\). This implication extends to \(q_S(x)=0\) by continuity, since every such \(x\) can be approached from the positive side by perturbing along a positive eigenvector with the appropriate sign. Applying the S-lemma \citep[Theorem 2.2]{R36} to \(-q_S\le0\Rightarrow q_T\ge0\) gives \(D_T-\lambda D_S\succeq0\) for some \(\lambda\ge0\). Strict feasibility follows from indefiniteness. The difference has trace zero and must vanish. Since \(D_T\ne0\), \(\lambda>0\). Conversely, positive proportionality rules out a strict reversal. 

For (iii), concavity of \(s\mapsto G(sv_i)\) puts the feasible gain above its chord. A supporting plane at \(d_{ir}\) bounds \(G(\delta)\) by \(G(d_{ir})+g_{ir}^{\top}(d_{ir}-\delta)\). Maximizing over protected increments of norm \(s\) or at most \(s\) gives \(U_{ir}\). The difference in (4c) is piecewise affine, with possible kinks only where two lines meet. Its minimum occurs at a listed point. \(\square\)

\textbf{Scope of part (i).} Equal dimensions matter. For example, take \(\mathcal D_A\) to be \(\operatorname{span}(e_1,e_2,e_3)\) and \(\mathcal D_B\) to be \(\operatorname{span}(e_1)\). Protect coordinate 3 under \(S\) and coordinate 2 under \(T\). Then \(D_S=e_2e_2^\top\) and \(D_T=e_3e_3^\top\) are nonproportional, yet B cannot win on either set. Even under equal dimensions the theorem allows an arbitrary gradient. A particular supervised task need not realize it.

\textbf{What can change the ordering?} If \(\mathcal D_A\cap\mathcal D_B=\{0\}\), the exceptional case \(D_T=cD_S\), \(c>0\), requires
\(P_{A,T}-cP_{A,S}=P_{B,T}-cP_{B,S}\).
The common range lies in the intersection, so both sides vanish. Nonzero projectors have norm one, forcing \(c=1\). Thus changing either protected space suffices for \emph{some} linear task to reverse. For a specified task, even distinct projectors can tie. If \(k=0\), the ball permits no improvement under (ii), and a forced step may incur a loss.

\textbf{Why checking the endpoints can fail.} At the origin in \(\mathbb R^4\), let A move coordinates 1 and 3, B move 2 and 4, and take the convex loss
\[
 L(x)=-4.32x_1-4x_2-2x_3-x_4+1.2x_1^2+|x_2|^3 .
\]
Protecting \(x_1+x_2\) leaves A ahead by \(s\). Protecting \(x_3+x_4\) instead leaves the first two axes. Both gains increase along their positive axes up to distance one, so their optimal difference is \(s(s-0.4)(s-0.8)\). A wins at 0.2 and 1.0, B at 0.6. Agreement at the endpoints gives no interval guarantee. The chord test avoids assuming concavity of the optimal value on a sphere.

\textbf{Why more than one rival line can help.}
Use the same supports at the origin with convex loss
\[
 L(x)=1.4x_1^2-3.08x_1+0.5x_2^2-2x_2-x_3-2x_4.
\]
Protect \(x_3+x_4\). On \([0.2,1]\) the chord for A is \(1.4s+0.28\). The three upper lines for B are \(2s\), \(1.8s+0.02\) and \(s+0.5\). Each fails to establish A's advantage at one endpoint. The minimum of the last two is bounded above by their average \(1.4s+0.26\). Thus A wins by at least 0.02 everywhere. Protecting \(x_1+x_2\) instead leaves gains \(s\) and \(2s\), so B wins throughout. This example separates the three-line test from using any one of its lines alone.

\end{document}